\documentclass[pdflatex,sn-mathphys]{sn-jnl}
\usepackage{longtable}
\normalbaroutside 
\mathcode`\;="603B
\mathcode`\`="0060
\usepackage{microtype,placeins}
\providecommand{\burl}[1]{\url{#1}}
\hypersetup{hidelinks,bookmarksnumbered,pdftitle={Adaptive Semantic Event Chains for Manipulation Understanding: Task-Guided Relational and Temporal Refinement},pdfauthor={Fatemeh Ziaeetabar}}
\newcommand{\STOP}{\mathrm{STOP}}
\newcommand{\cmip}{\mbox{CMI proxy}}
\newcommand{\sectlead}[1]{\par\smallskip\noindent\textbf{#1.}\enspace}
\begin{document}
\title[Adaptive Semantic Event Chains]{Adaptive Semantic Event Chains for Manipulation Understanding: Task-Guided Relational and Temporal Refinement}
\author*[1]{\fnm{Fatemeh} \sur{Ziaeetabar}}\email{fziaeetabar@ut.ac.ir}
\affil[1]{\orgname{Department of Computer Science, School of Mathematics, Statistics and Computer Science, College of Science, University of Tehran}, \orgaddress{\city{Tehran}, \country{Iran}}}
\abstract{Event-based relational representations of manipulation trade descriptive detail against the cost of evidence acquisition. Fixed event partitions can conceal task-relevant motion changes, whereas exhaustive enrichment evaluates relations regardless of their utility. We introduce Adaptive-eSEC, a neuro-symbolic framework coupling selective evidence acquisition with event refinement. From an enriched semantic event chain (eSEC)-inspired core, a learned estimator predicts the signed task-loss reduction from querying a supplementary relation on an entity pair and event, separating relational gain from the incremental gain of attempting a temporal split. A symbolic operator admits boundaries supported by acquired evidence, retains a fixed vocabulary, and distinguishes unqueried from unknown evidence. Across five training seeds on the H2O and EPIC-KITCHENS-100 validation splits, mean action Macro-F1 increases by 4.95 and 3.12 percentage points (pp) over Core, respectively. Scores are 0.26 and 0.14 pp below exhaustive relational--temporal enrichment while attempting 23.4\% and 24.8\% of its supplementary entries. On EPIC-KITCHENS-100, action anticipation improves mean class-averaged Recall@5 by 2.62 pp over Core. Conservative, model-conditional seed-level 95\% interval envelopes remain positive for both recognition contrasts against Core; smaller policy contrasts and noninferiority to exhaustive enrichment remain unresolved. Common-state interventions and same-ledger replay examine contextual utility and boundary placement. The findings support selective relational abstraction on the evaluated splits, with increased inference latency; participant-level generalization remains unestablished.}

\maketitle

\section{Introduction}
\label{sec:introduction}

A manipulation action is characterized not only by the objects involved but by the evolution of their relationships. Consider a hand moving relative to an object while maintaining contact: the direction of motion can reverse without a corresponding transition in contact or proximity. Whether this reversal is informative depends on the action, the interaction stage, and the evidence already encoded. The challenge is therefore not simply to obtain a richer representation of an interaction, but to determine which distinctions the representation needs to retain for the task at hand.

Semantic Event Chains (SECs) and enriched Semantic Event Chains (eSECs) provide an explicit abstraction of manipulation through changes in object relations~\cite{aksoy2011sec,ziaeetabar2017semantic}. Their event-based organization reduces the dependence on frame-level appearance and expresses interactions in a form amenable to structured reasoning~\cite{ziaeetabar2018recognition,ziaeetabar2020spatio}. Complementary work on graph-based video understanding represents actions through evolving object and actor relations~\cite{ji2020action,arnab2021unified,rodin2024action}. These approaches motivate an object-centric account of action semantics, particularly in egocentric settings where hands interact with objects over time. However, the adequacy of an abstraction is context dependent: a relation that resolves ambiguity in one interval may be redundant, unavailable, or even detrimental in another. Moreover, a representation built from an initial set of transitions may aggregate observations across an interval in which a supplementary relation changes state.

These observations motivate two coupled questions. Given a partially observed relational event chain, which additional evidence should be acquired, and when should that evidence change the temporal organization of the chain? A fixed enrichment strategy cannot explicitly condition acquisition on the current reasoning state. Conversely, a policy that selects features but retains a fixed event partition can recover relational information without exposing a newly informative temporal distinction. Exhaustive evaluation is a useful reference but does not identify the contribution of context-conditioned selection. Dynamic feature acquisition offers a foundation for selective inference~\cite{covert2023dynamic}; the additional challenge in an event-chain representation is that acquired information can change the structure on which subsequent inference operates.

We introduce Adaptive-eSEC, a neuro-symbolic framework that formulates relational abstraction as a sequential, cost-aware decision process. Starting from a compact, eSEC-inspired core, a neural reasoner evaluates the current event representation, and a learned utility estimator predicts the signed reduction in task loss associated with a feasible relation--pair--event query. The estimator distinguishes the gain from acquiring the relation at the current temporal resolution from the incremental gain of attempting a boundary refinement. The policy selects relational refinement (R), joint relational--temporal refinement (RT), or termination (STOP) before acquiring the supplementary evidence. A symbolic operator then updates the evidence ledger and, for RT, checks whether a certified transition supports a valid split. The vocabulary remains fixed; what changes is the acquired support and, when warranted, the event partition. Explicitly distinguishing unqueried from unknown evidence prevents an unattempted measurement from being interpreted as an observed absence or ambiguity.

We evaluate this mechanism under controlled observation interfaces on H2O~\cite{kwon2021h2o} and EPIC-KITCHENS-100~\cite{damen2022epic}, using recognition, anticipation, common-state counterfactual diagnostics, equal-cost family selection, comparable-cost policy comparisons and robustness tests. Same-ledger replay isolates temporal organization from the quantity of acquired evidence. The reported validation means show improved recognition relative to Core on both datasets and an acquisition ratio of approximately one quarter of exhaustive enrichment, at the expense of increased inference latency. A conservative sensitivity analysis based on five-seed summaries examines the impact of unknown cross-method seed covariance: the conditional recognition interval envelopes against Core remain positive on both splits, whereas the smaller contrasts against the noncontextual and entropy-based acquisition policies remain inconclusive. The analysis concerns variability across trained models on fixed validation data; it does not establish participant-level generalization or noninferiority to exhaustive enrichment.

The contributions of this work are threefold:
\begin{itemize}
\item An evidence-aware relational event representation that preserves a fixed admissible vocabulary, distinguishes unqueried from unknown evidence, and supports selective acquisition and reaggregation under explicit temporal constraints.
\item A context-conditioned neural utility estimator and symbolic refinement operator that separate relational gain from incremental structural gain and select among R, RT and STOP under an acquisition budget. The structural operator preserves acquired evidence and existing boundaries, without assuming that each refinement improves task performance.
\item A controlled evaluation of the acquisition--performance trade-off and the distinct roles of context, relation family and boundary placement, using matched observation interfaces, same-ledger replay and aggregate-based sensitivity bounds for selected five-seed performance contrasts.
\end{itemize}

Section~\ref{sec:related} positions the framework relative to existing work. Section~\ref{sec:method} develops the representation, utility estimator and refinement mechanism. Sections~\ref{sec:experimental_setup} and~\ref{sec:results} describe the evaluation protocol and findings, and Section~\ref{sec:conclusion} summarizes the conclusions and future directions.

\section{Related Work}
\label{sec:related}

\subsection{Relational representations of manipulation}
Semantic Event Chains describe manipulation through changes in pairwise object relations rather than appearance alone~\cite{aksoy2011sec}. Enriched SECs introduce additional spatial and motion information to improve the discrimination and prediction of manipulation actions~\cite{ziaeetabar2018recognition}. These approaches establish the value of an event-based symbolic abstraction and motivate the use of relations as the interface between perception and reasoning. Qualitative spatial object relation chains further exploit salient relational structure for explainable action recognition~\cite{hua2022salient}. The present work builds on this line of research but addresses a different decision problem: which supplementary relation should be evaluated on which support, given the information already available, and whether the resulting evidence warrants a change in the event partition. The operational core used here is inspired by eSEC rather than an exact reconstruction of its historical vocabulary.

\subsection{Structured video understanding and egocentric interaction}
Graph-based video models explicitly represent interactions among actors and objects across space and time. Action Genome organizes actions as compositions of spatio-temporal scene graphs~\cite{ji2020action}, while unified graph-structured models study the effect of graph organization and message passing on video understanding~\cite{arnab2021unified}. Learnable Markov logic jointly localizes action boundaries and recognizes actions through rules over changing visual relationships~\cite{jin2022complex}. Egocentric action scene graphs extend relational modeling to long-form first-person video~\cite{rodin2024action}, and motion primitives support compositional accounts of manipulation~\cite{dessalene2023therbligs}. These approaches establish the value of structured temporal reasoning, including boundary localization. Our focus is instead on a budgeted decision to acquire a supplementary relation within an existing event and subsequently test whether that evidence supports an internal boundary.

H2O provides reference hand and object geometry for studying bimanual manipulation~\cite{kwon2021h2o}; transformer-based methods exploit this interaction structure for recognition~\cite{cho2023unified}. EPIC-KITCHENS-100 provides a challenging natural egocentric setting for action recognition and anticipation~\cite{damen2022epic}. Hand-contact detection and the VISOR benchmark support observation interfaces based on hand--object interactions~\cite{shan2020hands,darkhalil2022visor}. Related forecasting approaches explicitly predict future hand motion and interaction hotspots~\cite{liu2022joint}. Adaptive-eSEC is complementary to these perception and forecasting models: it studies how available geometric observations are converted into task-relevant event representations, rather than proposing a new hand or object detector. Accordingly, its internal comparisons control the observation interface, and published scores under richer interfaces are treated as contextual rather than directly matched comparisons.

\subsection{Adaptive evidence acquisition and neuro-symbolic refinement}
Dynamic feature selection chooses evidence in an input-dependent manner rather than relying on a globally fixed subset. Mutual-information-based selection provides a principled means of estimating the value of an unobserved feature~\cite{covert2023dynamic}. This perspective motivates the acquisition policy in Adaptive-eSEC, but the decision space is defined over relations, entity pairs and event intervals, not a flat feature vector. Furthermore, the cost of acquiring a relation and the additional cost of attempting a temporal split are distinguished. The predicted gain is a task-loss reduction, which can be negative, rather than a guarantee of improved classification or a reduction in predictive entropy alone.

The distinctive integration in Adaptive-eSEC is the interaction between learned evidence utility and an explicit symbolic event structure. The neural policy chooses a query and refinement mode before accessing the selected support; the symbolic operator subsequently enforces confirmation and admissibility constraints. By retaining the same acquired evidence under R and RT, the framework permits counterfactual comparisons of temporal organization that do not confound boundary placement with acquisition volume. The contribution lies in their coupling within an evidence-aware event chain, rather than in adaptive feature selection or temporal segmentation in isolation.

\FloatBarrier

\section{Method}
\label{sec:method}

\begin{figure*}[!htbp]
    \centering
    \includegraphics[width=\textwidth]{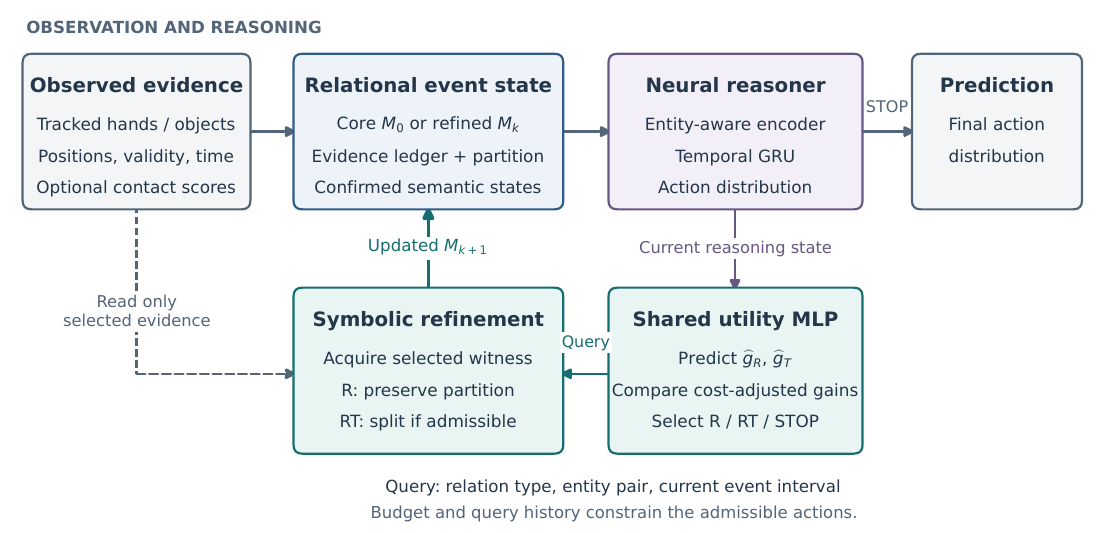}
    \caption{Overview of Adaptive-eSEC. The neural reasoner
    operates on the current relational event state and guides
    a shared utility estimator. A selected query acquires
    evidence for a particular relation, entity pair and event
    interval. Relational refinement (R) retains the current
    partition, whereas joint relational--temporal refinement
    (RT) can introduce an admissible event boundary.
    The updated representation is returned to the reasoner
    until the policy terminates.}
    \label{fig:adaptive_esec_architecture}
\end{figure*}

\begin{figure*}[!htbp]
    \centering
    \includegraphics[width=\textwidth]{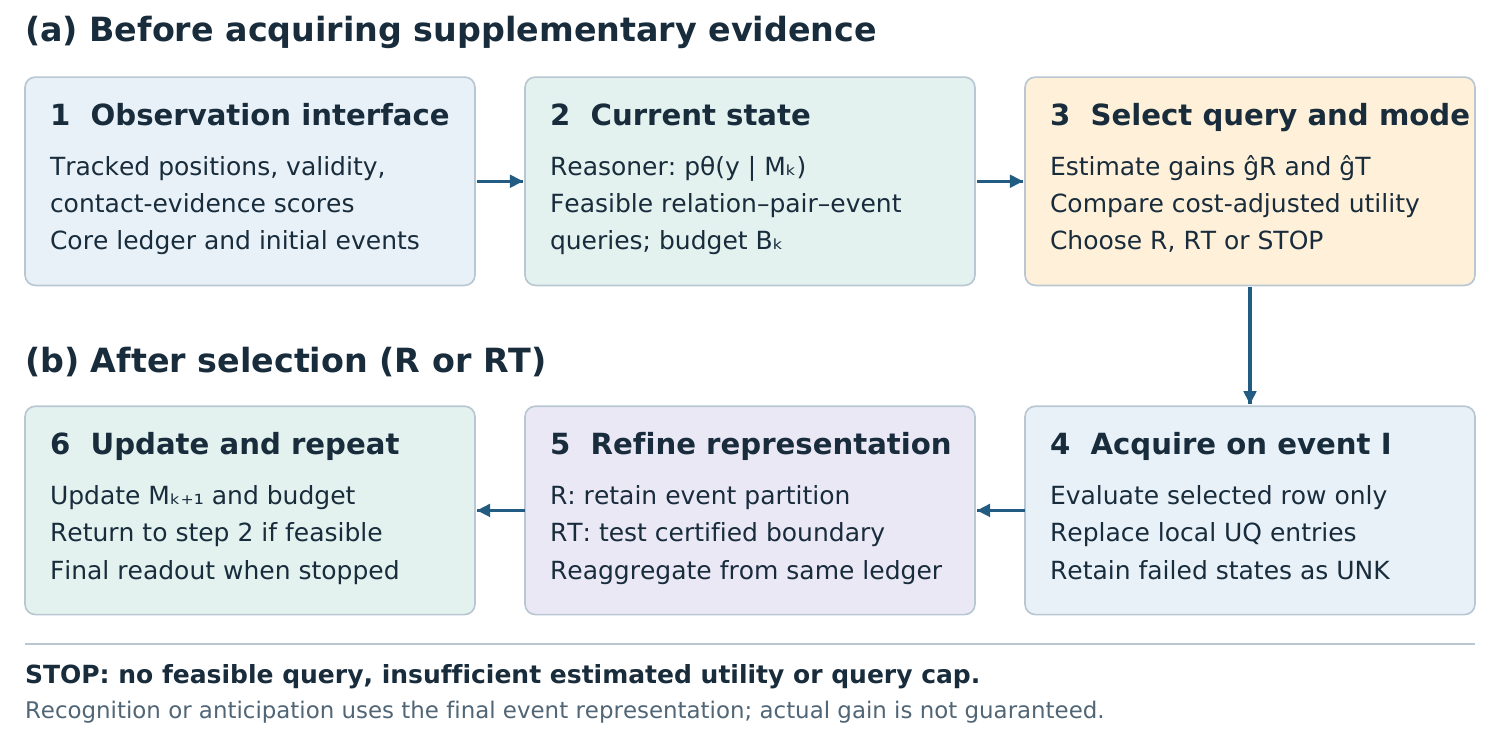}
    \caption{Decision chronology in Adaptive-eSEC. (a) The reasoner and utility estimator score feasible relation--pair--event queries from the current state; the choice of R, RT or STOP precedes acquisition. (b) The selected support is observed, the ledger is updated and an RT attempt may introduce a certified boundary. The updated state and budget determine the subsequent decision. The final task readout uses the terminal representation. Vector drawing prepared using ChatGPT-assisted code.}
    \label{fig:adaptive_decision_pipeline}
\end{figure*}

A fixed event partition can group together motions that call for different interpretations. At each step, Adaptive-eSEC either stops or jointly selects a supplementary relation, an entity pair, an existing event and a refinement mode. The mode determines whether the event may be split. The policy commits to this choice before observing the requested evidence. A subsequent symbolic test determines whether the new observation supports a split. Figure~\ref{fig:adaptive_esec_architecture} shows how the resulting event chain informs the next decision. The vocabulary is fixed throughout the sequence. Figure~\ref{fig:adaptive_decision_pipeline} separates the decisions made before acquisition from the symbolic operations performed after acquisition.

\FloatBarrier
\subsection{Evidence-aware relational event representation}
\label{sec:representation}

\noindent\textbf{Observations and relational vocabulary.}
Let $V=(v_t)_{t=0}^{T-1}$, $T\geq 1$, be the available sequence, with strictly increasing timestamps $\tau_t$. Each of the $n$ tracked entities $i$ is described by a position $\mathbf p_i(t)\in\mathbb R^d$, $d\in\{2,3\}$, a validity indicator $m_i(t)$, and a type (hand or object). Positions share a coordinate system and scale. In two dimensions, the relations describe image-plane geometry. For anticipation, all tracking, lagged measurements and temporal confirmations are confined to the observation window in Section~\ref{sec:interfaces}. Target labels and later frames are excluded from the observation interface.

Inspired by the transition-based abstraction of SEC and eSEC~\cite{aksoy2011sec,ziaeetabar2018recognition}, the initial vocabulary $\mathcal R_0$ comprises contact evidence, proximity, relative vertical position, and relative distance change. This operational vocabulary is distinct from an exact reconstruction of classical eSEC. For a valid entity pair, define
\begin{equation}
\begin{aligned}
\mathbf d_{ij}(t)&=\mathbf p_i(t)-\mathbf p_j(t),\\
d_{ij}(t)&=\|\mathbf d_{ij}(t)\|_2,\\
h_{ij}(t)&=\mathbf e_{\uparrow}^{\top}\mathbf d_{ij}(t),\\
\dot d_{ij}(t)&=\frac{d_{ij}(t)-d_{ij}(t-L)}{\tau_t-\tau_{t-L}},
\end{aligned}
\label{eq:core_geometry}
\end{equation}
where $\mathbf e_{\uparrow}$ is the upward coordinate direction and $L\geq 1$ is a causal lag. Proximity is near if $d_{ij}(t)\leq\delta_p$ and far otherwise. Thresholds $\pm\delta_h$ on $h_{ij}(t)$ distinguish below, aligned, and above, while $\pm\delta_v$ on $\dot d_{ij}(t)$ distinguish approaching, stable, and separating. Stability denotes an approximately constant relative distance, not absence of motion. Dynamic measurements require $t\geq L$ and valid observations of both entities throughout the lag window. A gap makes the state unknown. Contact evidence is restricted to hand--object pairs and discretized using lower and upper thresholds on a supplied contact-evidence score in $[0,1]$, with $0\leq\delta_C^-<\delta_C^+\leq1$. Scores at or below $\delta_C^-$ indicate no contact evidence, and those at or above $\delta_C^+$ indicate contact evidence. Both entities must be valid. Intermediate or unavailable scores are unknown. Proximity alone cannot establish physical contact. Without a contact-evidence source, all applicable contact entries are unknown.

The disjoint supplementary vocabulary $\mathcal R_+$ comprises discretized components and magnitude of relative velocity,
\begin{equation}
\mathbf u_{ij}(t)=\frac{\mathbf d_{ij}(t)-\mathbf d_{ij}(t-L)}{\tau_t-\tau_{t-L}}.
\label{eq:supplementary_velocity}
\end{equation}
Each coordinate component is mapped to negative, stable, or positive using $\pm\delta_v$, and the magnitude to low or high using $\delta_v$. The signed components distinguish directions of relative motion, while the magnitude captures its intensity even when relative distance is approximately constant. Only available coordinate dimensions are used. Proximity, distance change and speed each use one symmetric row per unordered pair. Vertical position has one row in each direction. Contact is indexed from hand to object, and velocity components use the fixed ordering $i<j$. Equality at a signed threshold belongs to the central category, and speed at the threshold is low. With left hand, right hand and object in that order, the core has $3(1+2+1)+2=14$ rows. The supplementary bank has $3(d+1)$ rows, giving 26 rows in three dimensions and 23 in two. Row count and feature width are independent. All thresholds are class-independent. Supplementary evidence is initially unqueried and is evaluated only on selected supports during adaptive inference. These relations are derived from the available positions, not from additional image acquisition or an independent sensor.

\noindent\textbf{Evidence and semantic transitions.}
Let $r=(q,i,j)$ denote an admissible relation instance of type $q$. The raw state $x_r(t)$ belongs to $\mathcal V_q\cup\{\mathrm{UNK},\mathrm{UQ}\}$, where $\mathcal V_q$ is the finite semantic vocabulary, UNK denotes unavailable or ambiguous evidence following an attempted observation, and UQ denotes an unattempted observation. Inapplicable instances are excluded from the admissible row set $\mathcal A$. A frame-level ledger $\mathcal L$ retains raw states, confirmed states $\bar x_r(t)$, and certified transitions. Raw UQ remains UQ in the confirmed ledger and raw UNK remains UNK. A new semantic state must persist for $H$ consecutive valid observations to be confirmed. Pending states remain unknown. An unknown or unqueried raw state resets confirmation. A return to the last confirmed state before a pending change is confirmed cancels that pending change. Neither initial confirmation nor reacquisition after a gap constitutes a transition. Let $\Delta_r(t)\in\{0,1\}$ indicate a certified change at its confirmation time, where certification refers only to the persistence rule, not independently verified physical truth. The initial boundary set is
\begin{equation}
\mathcal B_0=\{0,T\}\cup\{t:\exists r\in\mathcal A_0,\ \Delta_r(t)=1\},
\label{eq:initial_boundaries}
\end{equation}
where $\mathcal A_0\subseteq\mathcal A$ contains the core instances. The ordered boundaries $0=b_0<\cdots<b_K=T$ define the half-open event partition $\mathcal P_0=\{[b_{j-1},b_j)\}_{j=1}^{K}$.

\noindent\textbf{Event-level abstraction.}
For an event $I$ and a relation instance $r$ of type $q$, define counts for any $s\in\mathcal V_q\cup\{\mathrm{UNK},\mathrm{UQ}\}$, and normalize only over semantic states:
\begin{equation}
\begin{aligned}
n_{r,s}(I)&=\sum_{t\in I}\mathbf 1[\bar x_r(t)=s],\\
N_r(I)&=\sum_{s\in\mathcal V_q}n_{r,s}(I),\\
p_{r,I}(s)&=\frac{n_{r,s}(I)}{N_r(I)},\quad s\in\mathcal V_q,\ N_r(I)>0.
\end{aligned}
\label{eq:event_histogram}
\end{equation}
When $N_r(I)=0$, the histogram is zero-filled. To distinguish absence of evidence from semantic state frequency, define
\begin{equation}
\mathbf w_{r,I}=\frac{1}{|I|}\left(N_r(I),\ n_{r,\mathrm{UNK}}(I),\ n_{r,\mathrm{UQ}}(I)\right),
\label{eq:evidence_mask}
\end{equation}
where the three fractions sum to one. Event descriptors retain these distributions, certified state transitions at the event onset, and event durations $d(I)=\tau_u-\tau_l$ for $I=[l,u)$, extending the timestamp sequence with $\tau_T=\tau_{T-1}+\delta_\tau$ for a fixed positive sampling period $\delta_\tau$. Thus, after $k$ refinement steps, the representation is
\begin{equation}
M_k=(\mathcal A,\mathcal P_k,X_k,W_k),
\label{eq:relational_state}
\end{equation}
where $X_k$ and $W_k$ collect the event descriptors and evidence masks, respectively. The row universe is fixed for a given observation interface, but the support of acquired evidence within it is adaptive. The ledger is retained separately, allowing existing evidence to be reorganized without reacquisition. The complete refinement state is $S_k=(M_k,\mathcal L_k,B_k)$, where $B_k$ is the remaining budget. The fixed observation interface is available to the acquisition operator. This separation of evidence from its temporal organization enables the joint refinement mechanism introduced in the subsequent sections.

\begin{figure*}[!htbp]
\centering
\includegraphics[width=\textwidth]{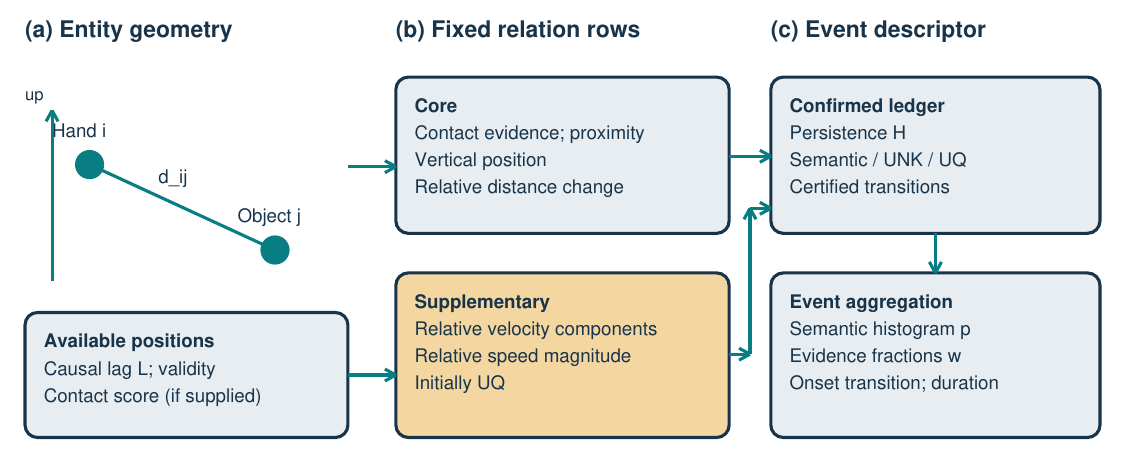}
\caption{Schematic of the observation interface, fixed relation rows and event aggregation. Contact evidence is supplied separately from geometric proximity; supplementary measurements are initially UQ. Confirmed semantic states and evidence availability are retained separately. Vector diagram prepared using ChatGPT-assisted code.}
\label{fig:evidence_geometry}
\end{figure*}

Figure~\ref{fig:evidence_geometry} summarizes the mapping from available entity geometry to the fixed relational vocabulary and evidence-aware event descriptors.

\FloatBarrier
\subsection{Context-dependent refinability estimation}
\label{sec:refinability}

\noindent\textbf{Neural reasoning over relational events.}
Given $M_k$ in Eq.~\eqref{eq:relational_state}, the reasoner encodes each relation instance $r$ within event $I$ using
\begin{equation}
\mathbf f_{r,I}=[\mathbf p_{r,I}\Vert\mathbf w_{r,I}
\Vert\mathbf t_{r,I}\Vert\mathbf e_q],
\label{eq:reasoner_descriptor}
\end{equation}
where $\mathbf p_{r,I}$ is the histogram in Eq.~\eqref{eq:event_histogram}, $\mathbf t_{r,I}$ encodes the certified onset transition (zero in its absence), and $\mathbf e_q$ identifies the relation type. The histogram has three entries with zero padding for binary relations. The three mask fractions, a nine-entry one-hot code for the ordered transition between state indices in $\{0,1,2\}$ and an eight-entry type indicator complete the descriptor, giving $3+3+9+8=23$ entries. Type indices are shared across interfaces. The depth component has no row in 2D, while its type coordinate remains reserved. The symbol $\Vert$ denotes concatenation. A shared edge encoder $\phi_e$ maps these descriptors to latent vectors. To retain information about the entities participating in each relation, a node encoder aggregates outgoing and incoming instances separately:
\begin{equation}
\begin{aligned}
\mathbf m_{i,I}^{+}&=\operatorname{Mean}_{r\in\mathcal O_i}\phi_e(\mathbf f_{r,I}),\\
\mathbf m_{i,I}^{-}&=\operatorname{Mean}_{r\in\mathcal J_i}\phi_e(\mathbf f_{r,I}),\\
\mathbf g_{i,I}&=\phi_n([\mathbf m_{i,I}^{+}\Vert\mathbf m_{i,I}^{-}\Vert\mathbf c_i]),
\end{aligned}
\label{eq:entity_pooling}
\end{equation}
where $\mathcal O_i$ and $\mathcal J_i$ are the outgoing and incoming row sets, and $\mathbf c_i$ encodes the entity type. Symmetric relations contribute to both endpoint channels. Empty pools are zero-filled. Each pooled edge vector has 32 entries. Appending a two-entry hand/object indicator to the two pools gives a 66-dimensional node input and a 32-dimensional node output. Concatenating the mean and sum of node outputs with duration, entity count and row count gives 67 entries. An affine projection followed by $\tanh$ produces $\mathbf z_I\in\mathbb R^{64}$. When available, descriptors of observed object categories may be appended under the same input protocol for all compared methods. The identity diagnostic distinguishes reference categories from detector predictions. The target action and its annotated noun are excluded from the inputs.

A single-layer gated recurrent unit (GRU)~\cite{cho2014learning} processes the ordered event embeddings. For $K_k=|\mathcal P_k|$, the action distribution is
\begin{equation}
\begin{aligned}
\mathbf h_j&=\operatorname{GRU}(\mathbf z_{I_j},\mathbf h_{j-1}),\\
p_\theta(y\mid M_k)&=\operatorname{softmax}
 (W_o\mathbf h_{K_k}+\mathbf b_o)_y,
\end{aligned}
\label{eq:reasoner_prediction}
\end{equation}
with zero initial hidden state. The same reasoner operates on the initial and refined representations. It has no direct access to the unqueried measurements or raw visual features. For the paired verb--noun label space, the proposed task-specific EPIC readout uses two softmax heads on the same final hidden state, with $p_\theta((v,n)\mid M)=p_{\theta,v}(v\mid M)p_{\theta,n}(n\mid M)$. The corresponding joint NLL is the sum of the two categorical NLLs. The query descriptor uses the concatenated marginal probability vectors rather than the Cartesian product. The signed gains below use the joint probability. H2O retains a single categorical head for each evaluated task.

\noindent\textbf{Decomposing refinement utility.}
Predictive uncertainty alone does not establish whether additional evidence can improve a decision. Adaptive-eSEC instead estimates the utility of a localized query $a=(r,I)$, where $r=(q,i,j)$ is a supplementary relation instance and $I\in\mathcal P_k$ is a current event. Admissible queries address entirely unattempted supports satisfying the shared minimum-length rule and budget constraint defined in Section~\ref{sec:learning_inference}. For acquired evidence $Z_a$, consider two alternative representations:
\begin{equation}
\begin{aligned}
M_{k,a}^{R}&=\mathcal U_R(M_k,\mathcal L_k,a,Z_a),\\
M_{k,a}^{RT}&=\mathcal U_{RT}(M_k,\mathcal L_k,a,Z_a).
\end{aligned}
\label{eq:paired_refinement_states}
\end{equation}
Both operators receive identical evidence, but only the latter may introduce a new event boundary (Section~\ref{sec:joint_refinement}). For the supervised target $y$, let $\ell(y,M)=-\log p_\theta(y\mid M)$. With the reasoner held fixed, the signed gains are
\begin{equation}
\begin{aligned}
g_R(M_k,a;y)&=\ell(y,M_k)-\ell(y,M_{k,a}^{R}),\\
g_T(M_k,a;y)&=\ell(y,M_{k,a}^{R})-\ell(y,M_{k,a}^{RT}).
\end{aligned}
\label{eq:refinement_gains}
\end{equation}
The first term measures the benefit of additional evidence under an unchanged partition, while the second measures the incremental effect of reorganizing the same evidence with the shared readout. Because the event count and descriptors may change, matched-count and order-aware controls are needed to distinguish boundary placement from increased temporal resolution. The sum $g_R+g_T$ equals the total loss reduction under RT. Either gain may be negative. If the split is rejected, $g_T=0$. Both gains depend on the current model and its input.

\noindent\textbf{Context-dependent utility prediction.}
Before acquiring $Z_a$, a query descriptor $\boldsymbol\xi_{k,a}$ concatenates the final reasoner state, its predicted class distribution, the GRU state at event $I$, the descriptor $\mathbf f_{r,I}$, the mean descriptor of all admissible rows associated with the same unordered entity pair, and query metadata. For $I=[l,u)$, the metadata are $((u-l)/T,l/T,B_k/C_{\mathrm{all}})$, where $C_{\mathrm{all}}$ is the full supplementary count defined in Section~\ref{sec:learning_inference}. The descriptor is constructed only when candidates exist. Its width is $2(64)+2(23)+3+C=177+C$, where $C$ is the number of entries in the probability vector. In the action experiments $C=36$ for H2O and $C=97+300=397$ for EPIC. Unqueried entries contribute only their availability status and known relation identity. A shared multilayer perceptron $F_\psi$ with a GELU hidden layer and two linear outputs estimates
\begin{equation}
(\widehat g_R,\widehat g_T)=F_\psi(\boldsymbol\xi_{k,a}).
\label{eq:utility_estimator}
\end{equation}
Under squared-error training, the outputs estimate conditional expected signed gains for the sampled query contexts. Their accuracy and generalization are empirical questions. Thus, utility is specific to the current representation, relation, entity pair and event rather than a fixed ranking of relation types. The supervised estimation procedure and cost-aware selection of R, RT or termination are described in Section~\ref{sec:learning_inference}. The estimates are recomputed after each refinement. The estimator sees the current predicted distribution, never the true class. In particular, hidden geometric values and the outcome of the candidate split test are unavailable at scoring time. The pair descriptor permits different scores for the same relation at the same time when evidence differs between pairs. Pairs with identical descriptors may remain indistinguishable.

\begin{figure*}[!htbp]
\centering
\includegraphics[width=\textwidth]{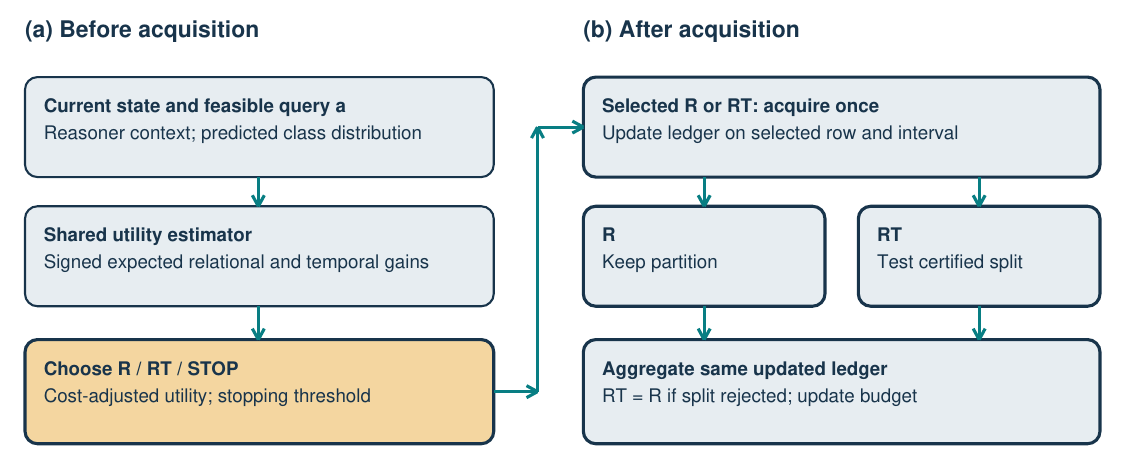}
\caption{Schematic of context-dependent query selection and same-ledger refinement. The policy chooses a mode before acquisition; STOP does not acquire evidence. R preserves the partition, whereas RT tests a certified boundary and falls back to R if no split is accepted. Vector diagram prepared using ChatGPT-assisted code.}
\label{fig:utility_same_ledger}
\end{figure*}

Figure~\ref{fig:utility_same_ledger} summarizes the separation between pre-acquisition utility estimation and post-acquisition symbolic refinement; the R and RT alternatives share the same acquired evidence.

\FloatBarrier
\subsection{Joint relational--temporal refinement}
\label{sec:joint_refinement}

\begin{figure*}[!htbp]
    \centering
    \includegraphics[width=\textwidth]{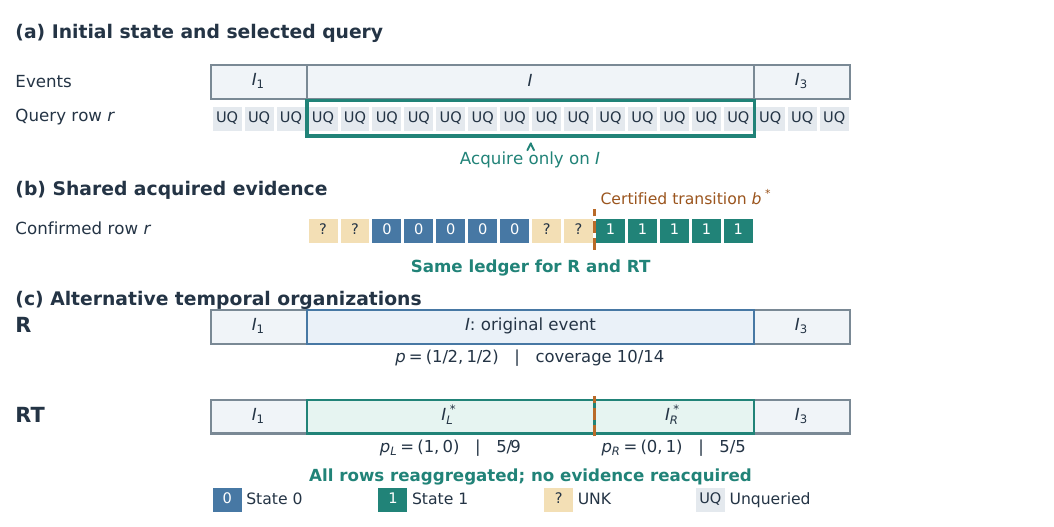}
    \caption{Joint relational--temporal refinement. A query acquires
    a supplementary relation on a single existing event. R retains
    the original partition, whereas RT introduces an admissible
    certified transition and reaggregates all rows on the resulting
    subintervals. Both alternatives use the same updated ledger.
    The displayed state pattern defines the analytical comparison. Pending confirmations
    are shown as unknown (UNK), and unqueried supports as UQ.}
    \label{fig:joint_refinement}
\end{figure*}

The utility decomposition in Eq.~\eqref{eq:refinement_gains} compares two representations that may differ in temporal organization but not in acquired evidence. Adaptive-eSEC constructs these alternatives through a shared ledger update followed by an optional partition refinement (Fig.~\ref{fig:joint_refinement}).

\noindent\textbf{Local evidence incorporation.}
For a selected query $a=(r,I)$ with $I=[l,u)\in\mathcal P_k$, the supplementary relation is evaluated only on $I$, using the past context required by Eq.~\eqref{eq:supplementary_velocity}. The acquired evidence $Z_a$ replaces the unqueried entries of row $r$ on this support. Lagged positions may precede $l$ but must remain inside the observed clip. Confirmation is initialized within the queried interval using the persistence rule of Section~\ref{sec:representation}. The updated ledger $\mathcal L'_k$ retains the raw and confirmed states and certified transitions. All previously attempted entries remain unchanged. Failed observations are recorded as UNK rather than left unqueried. Let $\operatorname{Agg}$ denote the event aggregation defined in Section~\ref{sec:representation}. The relational-only alternative is
\begin{equation}
M_{k,a}^{R}=\operatorname{Agg}(\mathcal L'_k,\mathcal P_k).
\label{eq:relational_update}
\end{equation}
Here and below, aggregation retains the fixed admissible row set $\mathcal A$. Thus R changes the local evidence support without introducing a new event.

\noindent\textbf{Evidence-supported structural refinement.}
A candidate boundary $b$ partitions $I$ into $I_L=[l,b)$ and $I_R=[b,u)$. A split is admissible only at a certified transition of the newly acquired relation and only if both subintervals satisfy minimum sample length, valid count and coverage requirements. Using the counts in Eq.~\eqref{eq:event_histogram}, define $\rho_r(J)=N_r(J)/|J|$ for a nonempty interval $J$. The candidate set is
\begin{equation}
\begin{aligned}
\mathcal T_a=\{b:\;&l<b<u,\ \Delta_r(b)=1,\\
 &|J|\geq m_{\min},\ N_r(J)\geq n_{\min},\\
 &\rho_r(J)\geq\rho_{\min},\quad J\in\{I_L,I_R\}\}.
\end{aligned}
\label{eq:admissible_splits}
\end{equation}
Here $m_{\min},n_{\min}\geq1$ are integers and $0<\rho_{\min}\leq1$. All counts and transitions here are obtained from $\mathcal L'_k$. The constraints exclude splits induced solely by missing evidence and ensure nonempty semantic distributions on both sides.

For $b\in\mathcal T_a$, write $p_L=p_{r,I_L}$, $p_R=p_{r,I_R}$, and $\alpha=N_r(I_L)/N_r(I)$. Since $p_{r,I}=\alpha p_L+(1-\alpha)p_R$, the reduction in within-event semantic heterogeneity is the weighted Jensen--Shannon divergence~\cite{lin1991divergence}. With $\mathsf H(p)=-\sum_s p(s)\log p(s)$ (natural logarithms and $0\log 0=0$), the structural score is
\begin{equation}
\begin{aligned}
D_r(I,b)&=\mathsf H(p_{r,I})-\alpha\mathsf H(p_L)\\
&\quad -(1-\alpha)\mathsf H(p_R),\\
S_r(I,b)&=\rho_r(I)D_r(I,b).
\end{aligned}
\label{eq:structural_score}
\end{equation}
The coverage factor discounts divergence estimated from sparsely observed evidence. The highest-scoring admissible boundary $b^*$ is selected, with ties resolved by the earliest boundary. The resulting partition is
\begin{equation}
\mathcal P'=\begin{cases}
(\mathcal P_k\setminus\{I\})\cup\{I_L^*,I_R^*\},&\text{if accepted},\\
\mathcal P_k,&\text{otherwise},
\end{cases}
\label{eq:partition_refinement}
\end{equation}
where acceptance requires $\mathcal T_a\neq\varnothing$ and $S_r(I,b^*)>\gamma$, with $0\leq\gamma<\log 2$. The partition is maintained in temporal order. Joint refinement then yields $M_{k,a}^{RT}=\operatorname{Agg}(\mathcal L'_k,\mathcal P')$. If no boundary is accepted, RT reduces exactly to R. For an accepted split, all relation rows are reaggregated from the same ledger on the new intervals, rather than copying parent-event descriptors. The boundary test uses no labels. The neural policy separately estimates the expected benefit of attempting a split. Confirmation is local to each acquisition support, so transitions spanning separately queried intervals may remain undetected.

\begin{figure*}[!htbp]
\centering
\includegraphics[width=\textwidth]{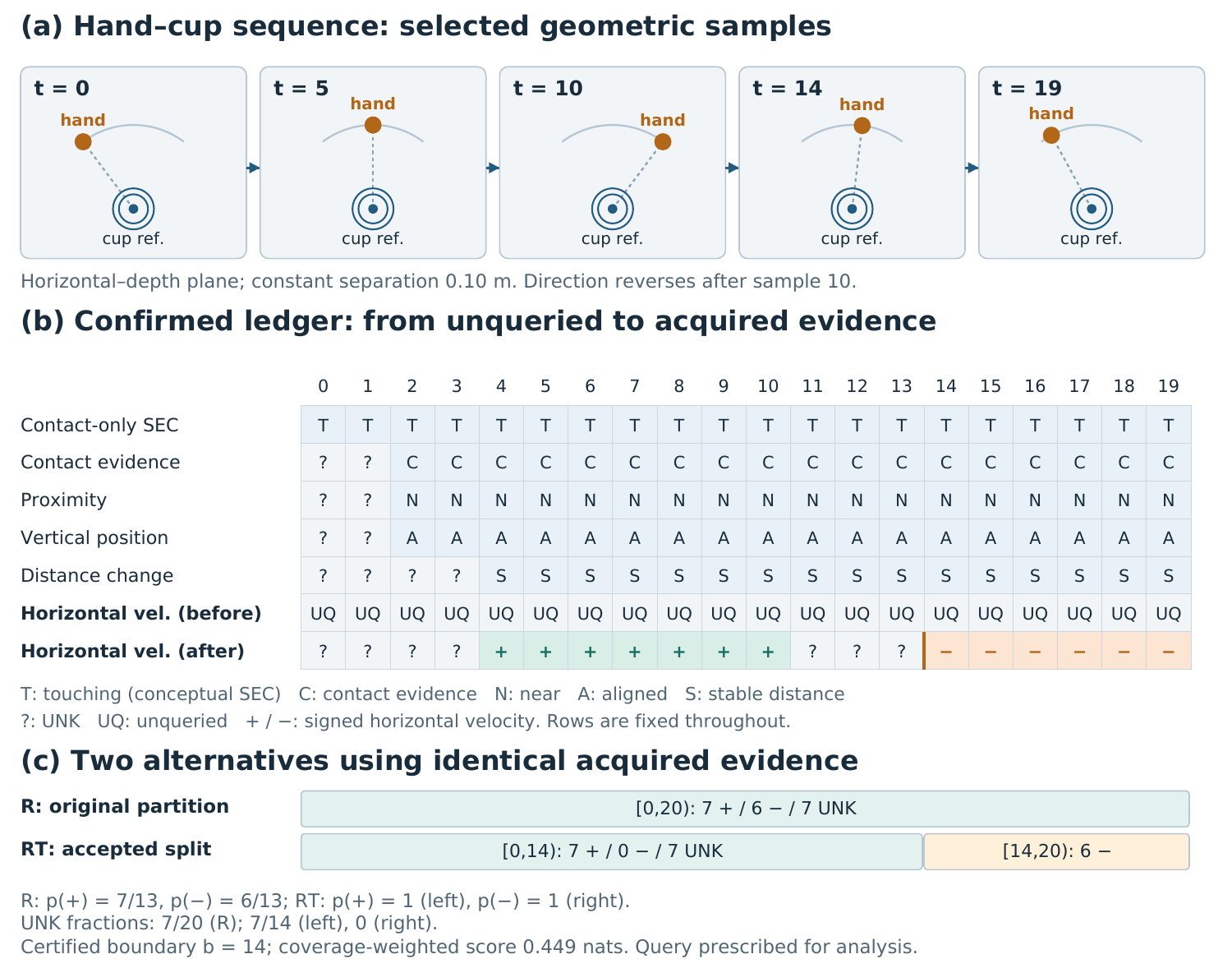}
\caption{Analytical hand--cup trajectory and event refinement. (a) Five geometric samples calculated from the specified coordinates; the hand reverses horizontal motion after sample 10. (b) Contact-only SEC reference, selected confirmed core rows, and horizontal relative velocity before and after the prescribed query. (c) R and RT aggregate the same ledger; the RT boundary at sample 14 separates the confirmed positive and negative states. Vector drawing prepared using ChatGPT-assisted code.}
\label{fig:analytical_trajectory}
\end{figure*}

\noindent\textbf{Analytical hand--cup trajectory.}
Figure~\ref{fig:analytical_trajectory} presents an analytical trajectory of a hand repositioning around a cup using a three-dimensional trajectory with constant hand--object distance and height. For samples $t=0,\ldots,19$ spaced by 0.1 seconds, one realization in meters is
\[
  x_t=0.012\bigl(\min\{t,20-t\}-5\bigr), \qquad
  \mathbf d_{\mathrm{hand,cup}}(t)=
  \bigl(x_t,0,\sqrt{0.1^2-x_t^2}\bigr)^{\top}.
\]
The hand reverses direction after sample 10. With $H=3$, $L=2$, $\delta_v=0.05$, $\delta_p=0.15$, $\delta_h=0.03$ and a constant contact score of 1, the core relations produce no certified internal boundary. A query of the horizontal relative velocity over $[0,20)$ yields seven confirmed positive states, six negative states and seven unknown states. R retains one event with a mixed histogram. The lagged velocity is zero at sample 11 and negative from sample 12. Its third consecutive negative value certifies the transition at sample 14, where RT can split the event. For $m_{\min}=4$, $n_{\min}=2$, $\rho_{\min}=0.5$ and $\gamma=0.05$, both children satisfy the admissibility conditions and the coverage-weighted score is $0.449$ nats. The query is prescribed here to isolate the structural operator.

\noindent\textbf{Structural guarantees.}
Each accepted split preserves all previous boundaries and adds exactly one internal boundary. For every admissible row and every confirmed state, including UNK and UQ, its count on $I$ equals the sum of its counts on $I_L^*$ and $I_R^*$. Event durations are additive under the same sampling-support convention. Moreover, entropy concavity and the entropy of the binary subinterval indicator give
\begin{equation}
0\leq S_r(I,b)\leq D_r(I,b)
\leq h_2(\alpha)\leq\log 2,
\label{eq:structural_bound}
\end{equation}
where $h_2(\alpha)=-\alpha\log\alpha-(1-\alpha)\log(1-\alpha)$. These properties establish evidence conservation and bounded structural refinement, not a guarantee of improved recognition. The estimator in Eq.~\eqref{eq:utility_estimator} predicts the task benefit of attempting RT. The gate $S_r>\gamma$ checks the realized change in the distribution of semantic states. An accepted split may increase classification loss. Conversely, a rejected split preserves the relational update and gives exactly $g_T=0$, even though the attempt carries a penalty.

\sectlead{Replaying a partition}
Let $\mathcal L_J$ be the final ledger of an adaptive trajectory and $M(P)=\operatorname{Agg}(\mathcal L_J,P)$. With the reasoner fixed, the effect of a partition $P$ relative to a reference $P'$ is
\begin{equation}
\Delta_{\mathrm{part}}(P,P';y)
 = \ell(y,M(P'))-\ell(y,M(P)).
\label{eq:replay}
\end{equation}
A comparison against $\mathcal P_0$ measures the total effect of reorganization. Comparisons against alternative partitions with $|P'|=|P|$ isolate the effect of cut locations given the event count. Replaying a final ledger holds the acquisition history fixed. A policy restricted to R from the outset may select a different history and answers a separate question.

\FloatBarrier
\subsection{Learning and cost-aware inference}
\label{sec:learning_inference}

\noindent\textbf{Decoupled supervised learning.}
The reasoner and refinement policy are trained on disjoint, group-separated subsets $\mathcal D_R$ and $\mathcal D_P$ of the training data. For each labelled sequence $(V,y)$ in $\mathcal D_R$, let $\mathcal S(V)$ contain its core representation, states reached by randomly sampled admissible R/RT queries, and fully enriched representations with and without temporal refinement. The reasoner is trained by minimizing
\begin{equation}
\mathcal J_R(\theta)=\frac{1}{|\mathcal D_R|}
\sum_{(V,y)\in\mathcal D_R}\frac{1}{|\mathcal S(V)|}
\sum_{M\in\mathcal S(V)}\ell(y,M).
\label{eq:reasoner_objective}
\end{equation}
Averaging within each sequence prevents clips with more sampled states from receiving greater weight. Exposure to multiple representations enables a shared readout for the paired utility comparisons, rather than confounding refinement with separately trained classifiers.

The resulting reasoner is frozen. On $\mathcal D_P$, admissible queries are sampled without replacement from reachable states, with remaining budgets sampled during target construction. Each affordable query is executed once to construct the paired alternatives in Eq.~\eqref{eq:paired_refinement_states}. Let $\mathcal G$ denote the resulting set of descriptors and signed gain targets $(\boldsymbol\xi,g_R,g_T)$. The policy is trained using
\begin{equation}
\mathcal J_P(\psi)=\frac{1}{2|\mathcal G|}
\sum_{(\boldsymbol\xi,g_R,g_T)\in\mathcal G}
\left\|F_\psi(\boldsymbol\xi)-[g_R,g_T]^\top\right\|_2^2.
\label{eq:policy_objective}
\end{equation}
Negative gains and rejected splits are retained, with $g_T=0$ when RT falls back to R. A single estimator is shared across relation types, entity pairs and events. The targets measure the marginal utility of each query in its current state. Sampling avoids exhaustive enumeration of multi-query trajectories. Labels supervise the losses only, and the descriptor in Eq.~\eqref{eq:utility_estimator} is computed before acquisition. The training groups remain separate from validation and test groups. Thresholds, budget settings and other hyperparameters are selected without test data.

\noindent\textbf{Cost-aware selection.}
Let $C(a)=|I|$ count the attempted supplementary relation--sample evaluations for a query $a=(r,I)$, including invalid observations. Let $C_{\mathrm{all}}$ be the number of initially unqueried supplementary entries and $B_0=\lfloor\beta C_{\mathrm{all}}\rfloor$ for a budget fraction $\beta\in[0,1]$. This unit-cost convention measures relational acquisition, not elapsed time or the cost of the upstream perception system. At step $k$, the feasible set $\mathcal Q_k(B_k)$ contains pairs $(r,I)$ with $I\in\mathcal P_k$ and supplementary row $r$ unqueried throughout $I$. Each pair must satisfy $|I|\geq 2m_{\min}$ and $C(a)\leq B_k$. These conditions depend only on the current ledger and partition, not on the values to be acquired. The current shared eligibility rule excludes short events even for R. The policy can therefore run out of queries before exhausting its budget.

For $a\in\mathcal Q_k(B_k)$, define the estimated net utilities
\begin{equation}
\begin{aligned}
U_R(a)&=\widehat g_R-\lambda_r C(a),\\
U_{RT}(a)&=\widehat g_R+\widehat g_T-\lambda_r C(a)-\lambda_t,
\end{aligned}
\label{eq:net_utilities}
\end{equation}
where $\lambda_r,\lambda_t\geq0$ penalize acquisition and an attempted structural refinement, respectively. The same structural penalty applies if RT does not produce a split. For a nonempty feasible set, select
\begin{equation}
(a_k,m_k)=\arg\max_{a\in\mathcal Q_k(B_k),\ m\in\{R,RT\}}U_m(a).
\label{eq:policy_selection}
\end{equation}
The query and mode are executed only if the maximum exceeds a nonnegative stopping threshold $\varepsilon$. Otherwise the policy stops. Ties are resolved by the fixed ledger-row and temporal-event enumeration order, with R preceding RT for the same query. The policy uses a one-step surrogate for minimizing the terminal loss plus accumulated costs, $\ell(y,M_J)+\lambda_r\sum_{k=0}^{J-1}C(a_k)+\lambda_t N_{RT}$, where $N_{RT}$ counts RT attempts. It does not guarantee a globally optimal refinement sequence. For any fixed query, $U_{RT}(a)-U_R(a)=\widehat g_T-\lambda_t$. Thus RT outranks R for that query precisely when $\widehat g_T>\lambda_t$. An RT attempt still requires the winning score to exceed $\varepsilon$. This decision uses expected loss reduction, whereas $\gamma$ in Section~\ref{sec:joint_refinement} controls acceptance after the observation arrives.

\sectlead{One-step reference decision}
For a state preceding the query cap, let $\mathcal D_k=\{\STOP\}\cup(\mathcal Q_k(B_k)\times\{R,RT\})$. With the same frozen reasoner and true label available to the evaluator, define the realized utility
\begin{equation}
V_k(a,m;y)=g_R+\mathbf 1[m=RT]\,(g_T-\lambda_t)-\lambda_r C(a),
\qquad V_k(\STOP;y)=0 .
\label{eq:realized}
\end{equation}
The oracle decision $d^\star_k$ and regret of a policy decision $\widehat d_k$ are
\begin{equation}
d^\star_k\in\arg\max_{d\in\mathcal D_k} V_k(d;y),\qquad
\mathcal R_k=V_k(d^\star_k;y)-V_k(\widehat d_k;y)\geq0.
\label{eq:regret}
\end{equation}
The oracle favors STOP at zero and otherwise uses the inference tie order. It scores every candidate from a separate copy of the same state. The resulting labels and losses are withheld from all deployable policies. Regret measures the loss of immediate net utility. A greedy sequence of oracle decisions need not maximize final accuracy.

\noindent\textbf{Budget-constrained inference.}
Starting from $M_0$ and its ledger, the reasoner and estimator evaluate the current state, select a feasible query and mode using Eqs.~\eqref{eq:net_utilities}--\eqref{eq:policy_selection}, and apply the operator in Section~\ref{sec:joint_refinement}. After each execution, $M_{k+1}=M_{k,a_k}^{m_k}$, the updated ledger is retained, and $B_{k+1}=B_k-C(a_k)$. The attempted support cannot be queried again, even if acquisition failed. A previous R decision cannot be upgraded to RT on the same support. The process terminates at an empty feasible set, insufficient estimated utility or a prescribed maximum $K_{\max}$ of executed queries. For $J$ executed queries, the final prediction and bounds are
\begin{equation}
\begin{aligned}
\widehat y&=\arg\max_y p_\theta(y\mid M_J),\\
\sum_{k=0}^{J-1} C(a_k)&\leq B_0,\\
|\mathcal P_J|&\leq |\mathcal P_0|+J\leq |\mathcal P_0|+K_{\max}.
\end{aligned}
\label{eq:inference_bounds}
\end{equation}
When all supplementary entries are initially unqueried, let $A_+=|\mathcal A\setminus\mathcal A_0|$ be the number of admissible supplementary rows. For $A_+>0$, $C_{\mathrm{all}}=TA_+$, and each query costs at most $T$. Thus the realized acquisition fraction also satisfies
\begin{equation}
\frac{\sum_{k=0}^{J-1} C(a_k)}{C_{\mathrm{all}}}
\leq \min\left(\beta,\frac{K_{\max}}{A_+}\right).
\label{eq:acquisition_fraction_bound}
\end{equation}
This bound can be loose when the initial partition contains short events or the policy terminates early. If $A_+=0$, no supplementary acquisition is possible and the relative acquisition fraction is undefined.
The budget constrains affordability and also enters the policy descriptor. Once $\lfloor\beta C_{\mathrm{all}}\rfloor\geq K_{\max}T$, increasing $\beta$ cannot make a new query affordable along a fixed history of at most $K_{\max}$ steps. It can still change the predicted utilities through $B_k/C_{\mathrm{all}}$. The final prediction is recomputed on the updated representation. For anticipation, the entire procedure uses only observations available at the specified cutoff.

\noindent\textbf{Computational considerations.}
For $T$ observations, $A=|\mathcal A|$ relation rows and $K_k=|\mathcal P_k|$ events, the dense ledger requires $O(TA)$ storage and the event descriptors require $O(K_k A)$, assuming fixed vocabulary sizes. With fixed feature dimensions, a reasoner pass has event-dependent work $O(K_k A+K_k n)$ for $n$ entities, in addition to indexing row incidences. For $Q_k=|\mathcal Q_k(B_k)|$ candidates, the shared MLP requires $O(Q_k)$ evaluations, excluding enumeration and descriptor preparation. In the current implementation, ledger scans and reaggregation may traverse all $TA$ entries. Pair descriptor construction also incurs row-indexing overhead. With straightforward indexing, row-incidence preparation costs up to $O(nA)$ and candidate feature preparation up to $O(Q_k A)$ for fixed descriptor dimensions. The weighted entropy scan uses prefix counts, requiring $O(|I|)$ work for a fixed vocabulary. The development implementation constructs split candidates even for R and discards them in that mode. These costs, together with repeated reasoning, are distinct from the counted acquisition cost. Lag-context reads, perception, training-target generation and memory overhead are not represented by $C(a)$. Consequently, reducing the number of evaluated relation--sample entries alone does not establish a runtime improvement, particularly because the supplementary relations share geometric intermediates.

\FloatBarrier
\section{Experimental Setup}
\label{sec:experimental_setup}
The evaluation asks whether the policy can identify useful evidence before acquisition and whether reorganizing that evidence changes the prediction. It uses two observation regimes and a separate contact diagnostic. Dataset totals describe the releases before observation filtering.

\FloatBarrier
\subsection{Datasets and data partitioning}
\label{sec:datasets}
H2O~\cite{kwon2021h2o,cho2023unified} provides synchronized hand and object poses for four participants handling eight object types. We group its 36 foreground actions into 11 verbs. EPIC-KITCHENS-100~\cite{damen2022epic} provides natural kitchen activities with 97 verb and 300 noun categories. VISOR~\cite{darkhalil2022visor} provides independent annotations for evaluating the contact proxy. Table~\ref{tab:datasets} distinguishes action instances, recordings and annotated frames.

\begin{table*}[!htbp]
\centering\footnotesize
\setlength{\tabcolsep}{4pt}\renewcommand{\arraystretch}{1.12}
\caption{Published split sizes before observation filtering. H2O interaction clips follow~\cite{cho2023unified}, with recording groups from the H2O split~\cite{kwon2021h2o}. EPIC and VISOR use their published counts~\cite{damen2022epic,darkhalil2022visor}.}
\label{tab:datasets}
\begin{tabular}{lrlrrr}\toprule
Dataset & Dimension & Split unit & Train & Val & Test \\ \midrule
H2O & 3D & Action clips & 569 & 122 & 242 \\
 & & Recording sequences & 15 & 3 & 6 \\
EPIC-KITCHENS-100 & 2D & Action segments & 67,217 & 9,668 & 13,092 \\
 & & Untrimmed videos & 495 & 138 & 67 \\
VISOR & 2D & Untrimmed videos & 115 & 43 & 21 \\
 & & Sparse annotated images & 32,857 & 7,747 & 10,125 \\
\bottomrule\end{tabular}
\end{table*}

\sectlead{Official evaluation units}
The H2O action manifests assign all configurations of participants 1 and 2 and configurations h1, h2 and k1 of participant 3 to training. Validation contains k2, o1 and o2 of participant 3. Participant 4 is held out for testing. Repetitions within a recording stay together. EPIC uses the official train, validation and test timestamp manifests, with each untrimmed video kept intact. Only the supplied time windows define a target segment. The class labels have no role in selecting entities or constructing tracks.

\sectlead{Internal training split}
A group shuffle with seed 2026 assigns $\lceil0.35G\rceil$ of the $G$ training groups to $\mathcal D_P$ and the rest to $\mathcal D_R$. The nominal reasoner/policy allocations are 9/6 recordings for H2O and 321/174 videos for EPIC. The first of up to 100 seeded draws with policy labels covered by reasoner training is retained, checking verb and noun separately on EPIC. If all draws fail, a documented training-only reallocation is required before scoring. Class inventories stay fixed, including categories absent from training. Retained groups, clips, class coverage and exclusions accompany each run. Empty or unreliable observations remain visible through the masks. Any unusable source file is excluded symmetrically with its reason recorded.

\sectlead{Separation of fitting and evaluation}
The primary configuration uses a fixed final epoch. Training-only development folds support calibration where necessary. Validation supplies public labels for paired evaluation and counterfactual diagnostics. Sensitivity analyses use validation descriptively and do not select the primary configuration. Official test evaluation follows protocol lock. Where required for EPIC testing, the model is refitted on train plus validation with the two training stages still separated by video. Hidden labels permit only metrics returned by the benchmark. VISOR calibration is confined to the intersection of VISOR and EPIC training videos. Its evaluation excludes all videos involved in fitting. Manual masks and associations never enter the recognition model.

\FloatBarrier
\subsection{Observation interfaces and task definitions}
\label{sec:interfaces}
All internal arms receive the same three entity slots, source observations and time windows. A 10-Hz grid uses the latest observation at or before each grid point, at most one period old and unused at the preceding grid point. Missing slots are invalid. No future interpolation, retrospective track repair or lag across a change in track identity is permitted.

\sectlead{H2O reference geometry}
The egocentric stream supplies the centroid of each valid 21-joint hand and the tracked object center. The adapter requires a verified point order, metric scale and camera-to-world convention. The world frame is aligned with positive $y$ upward. A conflicting object identifier invalidates continuity and triggers inspection of the affected clip. Contact remains UNK in the absence of an independent measurement. The principal model receives no object category. A separate identity diagnostic can attach a common externally observed category vector to every compared representation. Its availability and origin must be stated separately.

\sectlead{EPIC detected geometry}
The interface uses automatic hand and object detections~\cite{shan2020hands,damen2022epic}. The highest-confidence detection for each hand side is retained at confidence $\geq0.5$. Object association uses the detector's predicted offsets and eligible boxes at the same confidence threshold. For a continuing track, the eligible box with highest intersection-over-union (IoU) is retained if IoU is at least 0.3. Otherwise the highest-confidence linked object starts a new segment, resetting dynamic confirmation. Missing links invalidate the object. Detector order resolves ties. Centers are measured in image-diagonal units after vertical-axis reversal. Camera motion can therefore affect the estimated direction of movement.

A linked portable or stationary object contact is coded as 1. An explicit no-contact prediction with both slots valid is coded as 0. Ambiguous assignments and other states remain unknown. Detector confidence screens boxes and is distinct from the binary contact input. EPIC's class-agnostic boxes supply no noun identity. Under this interface, different nouns may induce nearly identical tracks.

\sectlead{Recognition and anticipation}
Recognition uses a complete trimmed segment. H2O uses a 36-class action head and a separately trained 11-class verb model for verb-level experiments. The EPIC action distribution factors into a verb and a noun head as in Section~\ref{sec:refinability}. A separate anticipation model sees only $[t_0-3\,\mathrm{s},t_0-1\,\mathrm{s})$ for target onset $t_0$. Unavailable history is masked. Neither the lag operator nor track association can read beyond the cutoff. Eligibility and class averaging follow the official anticipation lists~\cite{damen2022epic}.

\FloatBarrier
\subsection{Model architecture and training configuration}
\label{sec:config}
Table~\ref{tab:training_config} specifies the reference configuration. The same reasoner supervises and evaluates all query policies for a given task and seed. The EPIC readout concatenates 397 marginal probabilities in the descriptor and uses the sum of the two negative log-likelihoods (NLLs) for supervision.

\begin{table*}[!htbp]
\centering\footnotesize
\setlength{\tabcolsep}{5pt}\renewcommand{\arraystretch}{1.10}
\caption{Reference training and inference settings. H2O distances are in meters and EPIC distances in image-diagonal units. Speeds use the corresponding units per second. The split score and both loss gains use natural logarithms.}
\label{tab:training_config}
\begin{tabular}{p{.39\linewidth}p{.48\linewidth}}\toprule
Component & Setting \\ \midrule
Sampling rate; causal lag $L$; persistence $H$ & 10 Hz; 2 samples; 3 samples \\
Core thresholds $(\delta_p,\delta_h,\delta_v)$, H2O & $(0.15,0.03,0.05)$ \\
Core thresholds $(\delta_p,\delta_h,\delta_v)$, EPIC & $(0.08,0.025,0.06)$ \\
Contact score thresholds $(\delta_C^-,\delta_C^+)$ & $(0.20,0.80)$; unknown if unavailable \\
Split gates $(m_{\min},n_{\min},\rho_{\min},\gamma)$ & $(4,2,0.50,0.05)$; $\gamma$ in nats \\
Edge / node encoders & $23\!\to\!32$ / $66\!\to\!32$, GELU \\
Event projection; GRU & $67\!\to\!64$ (no identity), tanh; 1 layer, 64 units \\
Output heads & H2O: 11 or 36; EPIC: 97 and 300 \\
Policy estimator & 128-unit GELU hidden layer, 2 linear outputs \\
Optimization & AdamW; $10^{-3}$ LR; $(0.9,0.999)$ betas; $10^{-2}$ weight decay; $10^{-8}$ epsilon \\
Reasoner schedule & 40 H2O / 15 EPIC epochs; 1 clip/update, mean over states; gradient norm cap 5 \\
Policy schedule & 40 epochs; shuffled minibatches up to 32 targets; MSE \\
State/target sampling & at most 2 random acquisitions, up to 4 distinct candidates/state; sampled remaining budget \\
Policy costs; stopping & $\lambda_r=0.001$, $\lambda_t=0.05$, $\varepsilon=0$, $K_{\max}=5$ \\
Acquisition ceilings & $\beta\in\{0,.05,.10,.25,.50,1\}$ (primary $.50$); report realized cost \\
Seeds & 11, 23, 37, 53, 71; fixed internal split seed 2026 \\
\bottomrule\end{tabular}
\end{table*}

\sectlead{State sampling and decision depth}
The reasoner minimizes Eq.~\eqref{eq:reasoner_objective} over the core, up to two states from a uniform query rollout with equiprobable R and RT, and two exhaustive representations. Each clip contributes one update with its loss averaged over these states. There is no dropout or input augmentation in the primary fit. Learning rates remain fixed. With the reasoner frozen, the policy uses independently sampled states on $\mathcal D_P$. At each state, up to four candidate queries are drawn without replacement before filtering by a remaining budget sampled uniformly from the integers between zero and the number of unattempted supplementary entries. Surviving candidates supply both targets in Eq.~\eqref{eq:policy_objective}.

The training rollouts cover states after zero, one or two acquisitions. With a five-query inference cap, decisions four and five may occur at depths unseen during supervision. The primary evaluation retains this difference. A secondary analysis reports state support, prediction error and regret separately at depths $0$--$2$ and $3$--$4$ on held-out policy trajectories. A cap of seven also exposes depths 5 and 6, which are reported separately. An empty depth stratum is undefined. The initial common-state diagnostic and this on-policy check answer different questions.

\FloatBarrier
\subsection{Baselines and controlled comparisons}
\label{sec:controls}
\sectlead{Fixed and continuous representations}
Core leaves supplementary rows unqueried. Static-R confirms all supplementary rows over the entire clip and keeps the core partition. Static-RT adds all certified transition times of the global ledger. Neither uses the local split gate or query cap. They differ from adaptive inference in support and confirmation history. The eSEC-inspired control represents each core event by the dominant state of each core row and event duration, with missing or tied states encoded as unknown. A projected GRU classifies the sequence. This reduced control uses the available vocabulary and is distinguishable from the historical eSEC formulation~\cite{ziaeetabar2018recognition}.

The continuous GRU takes pairwise displacements, lagged velocities, their validity indicators and sample duration. Invalid components are zero-filled. A matched-observation temporal Transformer uses the same inputs with a 32-dimensional linear embedding, sinusoidal positions, two pre-normalized layers, four attention heads, feed-forward width 64 and masked mean pooling. Padding is excluded and an entirely unobserved sequence uses a zero pooled vector. Both controls have access to the same contact proxy and validity mask when available. Continuous channels use training-only standardization. The projected GRUs use width 64 and a $\tanh$ projection. All separately fitted controls use $\mathcal D_R$ and the reasoner optimization schedule. Input dimensions and parameter counts can differ across architectures.

\sectlead{Selection controls}
Random-RT draws a feasible query uniformly and requests RT. Fixed family chooses the relation family with the largest ratio of summed RT gains to summed entry costs on training states, then samples a feasible pair and interval uniformly within that family and attempts RT. Each stops at exhaustion of its candidate set, budget or query cap. Adaptive-R and Adaptive-RT restrict the learned policy to one mode. The noncontextual learned control uses identical targets and architecture, masking all features except relation type, normalized interval length and remaining budget. This comparison tests the additional value of the reasoner, pair and temporal context together.

\sectlead{Predictive entropy reduction}
Our proxy for conditional mutual information (CMI) is motivated by information-based acquisition~\cite{covert2023dynamic}. It uses the same two-output architecture, training states, costs and stopping rule. Write $h(M)=\mathsf H(p_\theta(\cdot\mid M))$, summing the two marginal entropies on EPIC. Its training targets are
\begin{equation}
h(M_k)-h(M_{k,a}^{R}), \qquad
h(M_{k,a}^{R})-h(M_{k,a}^{RT}).
\label{eq:entropy_proxy}
\end{equation}
Only training uses the two post-acquisition distributions to construct supervision. The proxy estimates a change in predictive uncertainty. Interpreting it as exact conditional mutual information would require additional distributional assumptions. A confidently incorrect prediction may reduce entropy while increasing NLL.

\sectlead{Structural controls}
The fixed replay uses the adaptive ledger on $\mathcal P_0$. Its order-aware counterpart augments each row with the three histogram and three coverage entries from each half of the event, dividing at the integer midpoint and zero-filling an empty half. A separately trained encoder with the same hidden widths accommodates the 12 extra row inputs. This control tests access to within-event order. All other replays use the original frozen reasoner.

For each core event with $s$ accepted cuts, the grid control places $s$ cuts as evenly as possible on the sample grid, resolving rounding ties toward the earlier sample. It tests temporal resolution and requires no certified transition. The random-valid control instead draws $s$ distinct times without replacement from the union of admissible candidates logged for RT attempts in that core event, before the score threshold. Only sets with every resulting segment at least $m_{\min}$ samples long are retained. Sampling is uniform over feasible sets, using ten seeded draws. Each candidate satisfied the support gates in its original query interval. The control changes the partition of a fixed ledger and does not simulate an alternative acquisition trajectory. The original accepted set is feasible by construction. If it is the only set, the clip remains in the comparison with identical boundaries. Record this frequency and include unsplit clips. These rules match the event count within every core event and preserve all core boundaries.

\FloatBarrier
\subsection{Evaluation metrics and counterfactual diagnostics}
\label{sec:metrics}
\sectlead{Ambiguity and task performance}
Exact collisions group identical complete classifier inputs after float32 conversion and signed-zero normalization, including length, duration, masks and ordered descriptors as applicable. If $n_{my}$ instances with input $m$ have class $y$, $n_m=\sum_y n_{my}$ and $N=\sum_m n_m$, the empirical collision error is
\begin{equation}
E_{\rm coll}=\frac{1}{N}\sum_m(n_m-\max_y n_{my}).
\label{eq:collision}
\end{equation}
For approximate overlap, sample each sequence at 16 equally spaced normalized time-bin centers, flatten and standardize using training statistics. For each validation instance average the fraction of its five nearest training neighbors with a different label, excluding its recording group and using Euclidean distance. Report eligible query counts. The two diagnostics have different interpretations. Exact conflicts constrain deterministic classification of the recorded inputs. Neighborhood overlap depends on a distance metric.

Recognition uses Top-1 and Top-5 accuracy, Macro-F1 over classes with ground-truth support, NLL and multiclass Brier score $N^{-1}\sum_i\sum_c(p_{ic}-\mathbf 1[y_i=c])^2$. EPIC uses the complete verb--noun product for action ranking and scoring. The official evaluator determines the benchmark class inventory. Anticipation uses class-mean Recall@5 for verbs, nouns and actions. Classes and missingness are shared across paired comparisons.

\sectlead{Direct policy evaluation}
A common pool contains the core and states after up to two uniform, budget-feasible random acquisitions, drawing each mode with probability one half. Pool construction is label-independent. All policies receive the same states and masks within a condition. A clip receives unit weight divided among its sampled states. Every feasible query and both modes are evaluated offline to obtain Eq.~\eqref{eq:regret}. The forced-family test holds the state, pair, interval and RT mode fixed and excludes STOP. It requires all compared families to be available. A separate uniform joint baseline samples uniformly over feasible query--mode pairs and stops only if none remain. It is distinct from the trajectory baseline Random-RT.

For eligible states, the two gain errors are mean absolute errors (MAEs) over feasible queries, averaged first within state. Spearman correlation ranks predicted and realized net utilities across feasible query--mode pairs with midranks for ties. Constant rankings are omitted with their frequency reported. Regret and STOP accuracy include STOP, with forced termination recorded separately. Positive, negative and zero net utilities define beneficial, harmful and neutral choices among executed queries. Family, pair, event and exact joint agreement are conditional on a positive oracle option. A predicted STOP then counts as a mismatch. Exact agreement requires the same family, pair, interval and mode under the tie rule. Mode F1 scores RT as positive against the better realized mode for the policy's chosen query, excluding STOP. The STOP task uses all states, with sensitivity and specificity alongside accuracy.

\sectlead{Context and interactions}
The one-step relation analysis (E7) compares available families on the same pair and event from an unchanged base state. The labels used for stratification enter only after the predictions are fixed. Stage is defined by the observed midpoint $(l+u)/(2T)$ in the first, middle or final third of the visible window, with exact internal boundaries assigned to the later bin. For positive-oracle joint agreement, stage and pair refer to the oracle query. For utility, they refer to the candidate under evaluation. The analysis tracks counts, validity, attempted length and gains per attempted sample, with length strata of 8--12, 13--20 and at least 21 samples. Class, pair and stage selection summaries require at least 30 eligible states. Smaller strata retain descriptive support counts. Analyses of anticipation and recognition use separate observation windows.

For a set $D$ of distinct families on the same support, let $M_D^R$ denote the joint fixed-partition update. With enough budget for both queries, the interaction of $A$ and $B$ is
\begin{equation}
F(D)=\ell(y,M)-\ell(y,M_D^R),\quad
\mathcal I_{AB}=F(\{A,B\})-F(\{A\})-F(\{B\}).
\label{eq:relation_interaction}
\end{equation}
The cost of the joint update is $2|I|$. The singleton total gain $G=g_R+g_T$ in Appendix~\ref{sec:full_context_results} includes the effect of allowing a split. The interaction uses fixed partitions throughout.

\sectlead{Corruption and faithfulness}
Independent masking removes 10, 20 or 30\% of valid slot observations. Uniformly located gaps of 0.2, 0.5 or 0.8 seconds remove all slots and contacts, truncated to the clip. Independent zero-mean Gaussian noise with coordinate SD 0.005, 0.01 or 0.02 in the interface units precedes quantization. Flips of 5, 10, 20 or 30\% apply only to known binary contact entries. Each corruption is applied separately at the input. All policies share five perturbation draws per clip and level. Metrics are averaged over draws within seed. VISOR evaluation matches detections to annotated hands of the same side and objects by maximum IoU of enclosing boxes, requiring a unique match at IoU $\geq0.5$ for both members. Unannotated associations never count as negatives. The evaluation protocol includes known reference pairs, matched and decided counts, conditional precision, recall, F1, decision coverage among eligible reference pairs and recall including missed positives.

To test evidence dependence, remove the acquired query with highest predicted net utility at acquisition. Compare with ten random draws with replacement from other acquired queries of identical length and confirmed sample count. All arms use the same clips with a matched alternative. The matching criterion defines the excluded clips. Erase the chosen row on its original support, including associated transitions. One replay freezes the final boundaries. The other starts from $\mathcal P_0$ and replays retained RT attempts in acquisition order, evaluating the original confirmed evidence on intersections with current events and accepting at most the highest-scoring admissible split per attempt. No new acquisition or policy selection is permitted. The identity-only control keeps core values and attempted support masks, maps all attempted supplementary values to UNK, clears their transitions and uses $\mathcal P_0$.

\sectlead{Sensitivity and failure review}
The one-factor sweeps keep all other settings fixed. Changes to $H$ or $\gamma$ require new training states and refitting. Changes to the budget or cap reuse the policy. Secondary calibration checks scale the geometric thresholds by $\{0.75,1,1.25\}$ and vary $\lambda_r\in\{0.0005,0.001,0.002\}$ and $\lambda_t\in\{0.025,0.05,0.10\}$. For error review, a fixed seed selects up to 100 validation errors per dataset, stratified by true class and weighted by inverse sampling probability. Two reviewers code up to 30 common cases, recording raw agreement and Cohen's $\kappa$ before adjudication. The coding hierarchy gives priority to insufficient geometry, followed by persistent semantic ambiguity under exhaustive geometry, harmful relational acquisition ($g_R<0$), harmful accepted split ($g_T<0$) and other errors. Reviewers check whether the corresponding replay changes the erroneous prediction. Negative gain alone is insufficient to attribute a final error.

\FloatBarrier
\subsection{Statistical analysis and computational evaluation}
\label{sec:stats}
\sectlead{Summary statistics and comparison scope}
For recognition and anticipation, the reported means and sample standard deviations (SDs) summarize the five training seeds in Table~\ref{tab:training_config}. Metrics are computed over the eligible evaluation samples within each seed. Internal comparisons use the same observation interface and evaluation split. Differences are expressed in percentage points (pp); a positive difference favors Adaptive-eSEC for Macro-F1 and Recall@5. Between-seed SDs describe variability across fitted models on the evaluated split, not uncertainty over independent participants. H2O validation comprises three recordings from one participant, precluding estimation of between-participant uncertainty on this split. Participant-cluster confidence intervals and multiplicity-adjusted significance tests are not available.

\sectlead{Aggregate-based uncertainty bounds}
For two methods with paired seed scores $A_j$ and $B_j$ ($j=1,\ldots,n$, $n=5$), let $\bar d=\bar A-\bar B$ and $s_d$ be the sample SD of $A_j-B_j$. By the triangle inequality for centered score vectors, $s_d\leq s_A+s_B$, regardless of the unreported cross-method seed correlation. Allowing for rounding of each reported mean and SD to two decimals, define $U=s_A+s_B+0.01$ pp. A deterministic envelope for each observed seed difference is $[\bar d-0.01-(n-1)U/\sqrt n,\,\bar d+0.01+(n-1)U/\sqrt n]$, since the largest absolute centered deviation of $n$ values with sample SD $s_d$ is at most $(n-1)s_d/\sqrt n$. This bound concerns the five observed seeds only.

As a complementary sensitivity calculation, under an independent, normally distributed paired-seed difference model conditional on the fixed evaluation split, the usual two-sided 95\% paired $t$ interval is contained in $[\bar d-0.01-t_{0.975,n-1}U/\sqrt n,\,\bar d+0.01+t_{0.975,n-1}U/\sqrt n]$. This conservative envelope is computed from the displayed summaries, with endpoints rounded outward. It is not the measured paired interval, does not account for validation-sample variability, and is not a simultaneous confidence region. The seed-distribution assumptions cannot be checked from the summaries. We use these post hoc bounds as sensitivity diagnostics, not confirmatory hypothesis tests.

\sectlead{Performance--acquisition and structural comparisons}
We assess the acquisition--performance trade-off by comparing the realized acquisition ratio and action Macro-F1 with exhaustive Static-RT. A 1 pp performance tolerance and an acquisition ratio of at most 50\% serve as numerical reference criteria; satisfying them at the point-estimate level does not establish statistical noninferiority. For structural replay, a 1 pp advantage over each count-matched control serves as a descriptive reference for the contribution of boundary placement. We retain the separate comparisons with order-aware fixed replay to distinguish boundary effects from within-event order information.

\sectlead{Cost and timing}
Across clips $i$, the reported cost is $100\sum_i\sum_{k<J_i}C(a_{ik})/\sum_i C_{\mathrm{all},i}$. A common ceiling permits different realized costs. Cost-matched comparisons use common observed costs or linear interpolation between adjacent distinct costs within the overlapping range, with both endpoints identified. Exact matching is confined to the forced-family comparison. Timing uses cached observations, batch size one, FP32, a single RTX 4090 and 50 warm-up clips, with synchronization around each forward trajectory and peak allocation reset per clip. The reported post-observation profile includes mean and median latency, quartiles, query and event counts, and trainable parameters; it excludes upstream detection, observation preparation and training-target generation.

\FloatBarrier
\section{Results}
\label{sec:results}
Internal comparisons use matched observation interfaces; published benchmark scores provide external context. Results are descriptive, supplemented by aggregate-based seed-uncertainty sensitivity bounds as defined in Section~\ref{sec:stats}.

\FloatBarrier
\subsection{Representational ambiguity and recoverability}
\label{sec:ambiguity}
Two clips can have different labels while inducing the same input to the classifier. A second, weaker form of ambiguity arises when differently labelled clips occupy nearby regions of the representation space. Tables~\ref{tab:recover} and~\ref{tab:collision} distinguish these cases using the definitions in Section~\ref{sec:metrics}.

\begin{table}[!htbp]
\centering\footnotesize
\setlength{\tabcolsep}{5pt}\renewcommand{\arraystretch}{1.12}
\caption{Overlap and action Macro-F1 (\%) with NLL in nats. The observation regimes are evaluated separately.}
\label{tab:recover}
\begin{tabular}{lrrrrrr}\toprule
 & \multicolumn{3}{c}{H2O} & \multicolumn{3}{c}{EPIC} \\
Representation & Overlap & F1 & NLL & Overlap & F1 & NLL \\ \midrule
eSEC-inspired & 42.37 & 62.83 & 1.587 & 56.8 & 19.72 & 4.79 \\
Core & 39.82 & 64.17 & 1.492 & 54.6 & 21.36 & 4.61 \\
Static-R & 36.14 & 67.24 & 1.381 & 52.1 & 23.18 & 4.48 \\
Static-RT & 33.68 & 69.38 & 1.296 & 50.2 & 24.62 & 4.35 \\
Continuous geometry & 32.91 & 69.76 & 1.273 & 49.6 & 24.81 & 4.32 \\
Adaptive-eSEC & 34.12 & 69.12 & 1.314 & 51.0 & 24.48 & 4.37 \\
\bottomrule
\end{tabular}
\end{table}

\begin{table}[!htbp]
\centering\footnotesize\setlength{\tabcolsep}{4pt}
\caption{Exact-collision error (\%). Rates depend on integer conflict counts and eligible sample sizes.}\label{tab:collision}
\begin{tabular}{lrrr}\toprule
Representation & H2O geometry & H2O + identity & EPIC geometry \\ \midrule
Core & 8.4 & 6.1 & 10.2 \\
Static-R & 5.9 & 4.2 & 7.6 \\
Static-RT & 4.1 & 3.0 & 5.9 \\
Continuous geometry & 0.0 & 0.0 & 0.1 \\
\bottomrule\end{tabular}\end{table}

In this comparison, Static-R improves Macro-F1 over Core by 3.07 pp on H2O and 1.82 pp on EPIC while preserving the partition. The accompanying decrease in overlap is consistent with some ambiguities being resolved by the supplementary motion cues. Static-RT narrows the gaps to continuous geometry further. The identity-conditioned column asks how much information might be supplied by a separately observed category. It is excluded from the primary comparison. Even an exact collision rate of zero would leave open the question of generalization to new recordings.

\FloatBarrier
\subsection{Manipulation recognition}
\label{sec:recognition}
Table~\ref{tab:recogn} separates improvements over the initial representation from the comparison with exhaustive enrichment. The entropy-based control provides a particularly relevant comparison because both estimators condition on the current reasoning state.

\begin{table}[!htbp]
\centering\footnotesize
\setlength{\tabcolsep}{5pt}\renewcommand{\arraystretch}{1.12}
\caption{Validation action Macro-F1 (\%). Entries are means and between-seed SDs.}
\label{tab:recogn}
\begin{tabular}{lrr}\toprule
Method & H2O & EPIC-KITCHENS-100 \\ \midrule
eSEC-inspired & 62.83 $\pm$ 2.14 & 19.72 $\pm$ 0.83 \\
Core & 64.17 $\pm$ 1.83 & 21.36 $\pm$ 0.64 \\
Static-R & 67.24 $\pm$ 1.56 & 23.18 $\pm$ 0.72 \\
Static-RT & 69.38 $\pm$ 1.72 & 24.62 $\pm$ 0.58 \\
Random-RT & 65.81 $\pm$ 2.27 & 21.94 $\pm$ 0.91 \\
Adaptive-R & 67.43 $\pm$ 1.48 & 23.41 $\pm$ 0.67 \\
Adaptive-RT & 68.72 $\pm$ 1.61 & 24.13 $\pm$ 0.75 \\
Noncontextual & 67.05 $\pm$ 1.76 & 22.93 $\pm$ 0.79 \\
\cmip{} & 67.56 $\pm$ 1.94 & 23.62 $\pm$ 0.81 \\
Adaptive-eSEC & 69.12 $\pm$ 1.37 & 24.48 $\pm$ 0.63 \\
\bottomrule\end{tabular}
\end{table}

\begin{table}[!htbp]
\centering\footnotesize\setlength{\tabcolsep}{4pt}
\caption{Validation action scores. T1 and T5 denote Top-1 and Top-5 accuracy. Accuracy and Macro-F1 are percentages and NLL is in nats.}\label{tab:recogn_extended}
\begin{tabular}{lrrrrrrrr}\toprule
Method & H2O T1 & T5 & F1 & NLL & EPIC T1 & T5 & F1 & NLL \\ \midrule
Core & 68.4 & 91.2 & 64.17 & 1.492 & 25.8 & 49.3 & 21.36 & 4.61 \\
Continuous geometry & 74.0 & 94.0 & 69.76 & 1.273 & 29.5 & 54.0 & 24.81 & 4.32 \\
Matched Transformer & 73.1 & 93.1 & 68.80 & 1.340 & 28.6 & 53.0 & 24.02 & 4.39 \\
Static-RT & 73.6 & 93.8 & 69.38 & 1.296 & 29.2 & 53.8 & 24.62 & 4.35 \\
Random-RT & 69.9 & 91.8 & 65.81 & 1.45 & 26.5 & 50.1 & 21.94 & 4.55 \\
\cmip{} & 71.5 & 92.8 & 67.56 & 1.37 & 28.1 & 52.2 & 23.62 & 4.43 \\
Adaptive-eSEC & 73.3 & 93.6 & 69.12 & 1.314 & 29.0 & 53.5 & 24.48 & 4.37 \\
\bottomrule\end{tabular}\end{table}

\begin{table}[!htbp]
\centering\footnotesize\setlength{\tabcolsep}{4pt}
\caption{EPIC verb and noun scores (\%). Action scores use the joint distribution in Table~\ref{tab:recogn_extended}.}\label{tab:epic_heads}
\begin{tabular}{lrrrrrr}\toprule
Method & Verb T1 & Verb T5 & Verb F1 & Noun T1 & Noun T5 & Noun F1 \\ \midrule
Core & 48.2 & 79.1 & 35.6 & 38.4 & 64.5 & 27.2 \\
Static-RT & 52.3 & 82.4 & 39.1 & 42.1 & 68.2 & 30.5 \\
\cmip{} & 50.9 & 81.2 & 37.8 & 40.9 & 67.0 & 29.2 \\
Adaptive-eSEC & 52.0 & 82.1 & 38.8 & 41.9 & 68.0 & 30.3 \\
\bottomrule\end{tabular}\end{table}

Continuous geometry has the highest action Macro-F1 among the methods in Table~\ref{tab:recogn_extended}. The difference from Adaptive-eSEC is 0.64 pp on H2O and 0.33 pp on EPIC. The Transformer comparison controls the source observations while changing the temporal model. The EPIC breakdown in Table~\ref{tab:epic_heads} is especially important because class-agnostic tracks offer limited information about noun identity. For Core, Static-RT, the \cmip{} and Adaptive-eSEC, respectively, the action Brier scores are 0.46, 0.39, 0.42 and 0.40 on H2O and 0.88, 0.85, 0.86 and 0.85 on EPIC.

\sectlead{Published benchmark context}
Table~\ref{tab:published} gives literature results under their original protocols. Video appearance, articulated hand poses and mesh contact provide information beyond the three tracked centers. Conversely, the H2O interface in this study uses privileged reference geometry. These differences preclude a controlled ranking against the published models. Official held-out scores for Adaptive-eSEC remain unavailable.

\begin{table}[!htbp]
\centering\footnotesize\setlength{\tabcolsep}{4pt}
\caption{Published Top-1 accuracy (\%) under the original evaluation protocols. EPIC values give verb/noun/action. Sources are Kwon et al.~\cite{kwon2021h2o}, Cho et al.~\cite{cho2023unified} and Damen et al.~\cite{damen2022epic}.}
\label{tab:published}
\begin{tabular}{p{.26\linewidth}p{.27\linewidth}rr}\toprule
Method/dataset & Observation & Validation & Test \\ \midrule
H2O SlowFast & Video & 86.00 & 77.69 \\
H2O TA-GCN & Predicted hand/object pose & 86.78 & 79.25 \\
H2OTR & Mesh + contact (2,000 pts) & 92.6 & 90.9 \\
EPIC SlowFast & Video & 63.79/48.55/36.81 & 65.56/50.02/38.54 \\
\bottomrule\end{tabular}\end{table}

\sectlead{Magnitude of the primary contrasts}
Table~\ref{tab:paired_targets} consolidates the principal observed contrasts. The recognition gains against the context-sensitive \cmip{} are smaller than those against Core. The comparison with Static-RT is interpreted jointly with acquisition in Section~\ref{sec:efficiency}.

\begin{table}[!htbp]
\centering\footnotesize\setlength{\tabcolsep}{5pt}
\caption{Observed differences in the principal internal comparisons (pp). Positive values favor Adaptive-eSEC or adaptive replay. Recognition and structural replay use action Macro-F1; anticipation uses action class-mean Recall@5. Differences are calculated from the reported aggregate scores and are descriptive. A dash denotes a task not evaluated in this comparison.}
\label{tab:paired_targets}
\begin{tabular}{llrr}\toprule
Task & Comparator & H2O & EPIC-KITCHENS-100 \\ \midrule
Recognition & Core & +4.95 & +3.12 \\
 & Random-RT & +3.31 & +2.54 \\
 & Noncontextual & +2.07 & +1.55 \\
 & \cmip{} & +1.56 & +0.86 \\
 & Static-RT & -0.26 & -0.14 \\ \midrule
Structural replay & Order-aware fixed & +1.76 & +1.25 \\
 & Random valid & +1.35 & +0.91 \\
 & Even grid & +1.61 & +1.08 \\ \midrule
Anticipation & Core & -- & +2.62 \\
 & Random-RT & -- & +2.22 \\
 & \cmip{} & -- & +0.71 \\
\bottomrule\end{tabular}\end{table}

\sectlead{Sensitivity to unreported seed covariance}
Table~\ref{tab:seed_envelopes} quantifies the uncertainty compatible with the marginal seed summaries in Tables~\ref{tab:recogn} and~\ref{tab:anticip}. The conservative conditional $t$ envelopes remain above zero for recognition against Core on both datasets and Random-RT on EPIC, and for anticipation against Core and Random-RT on EPIC. The envelopes for the noncontextual and \cmip{} recognition comparisons include zero. The exhaustive-enrichment comparisons also include zero and extend below the $-1$ pp reference tolerance; consequently these data do not establish noninferiority. The deterministic observed-seed bounds in Section~\ref{sec:stats} additionally imply positive differences for each of the five EPIC seeds for recognition against Core and anticipation against Core and Random-RT, conditional on the reported summaries and matched seed scores. These findings do not establish participant-level significance. No uncertainty bounds are assigned to same-ledger replay or acquisition ratios, for which the corresponding seed SDs are not reported.

\begin{table}[!htbp]
\centering\footnotesize
\setlength{\tabcolsep}{3.5pt}\renewcommand{\arraystretch}{1.13}
\caption{Aggregate-derived conservative conditional 95\% paired $t$-interval envelopes (pp), with point differences $\Delta$. These are marginal sensitivity bounds for training-seed variation on fixed validation splits, not empirical paired intervals or participant-level confidence intervals. A dash denotes an unavailable task.}
\label{tab:seed_envelopes}
\begin{tabular}{llrrrr}\toprule
 & & \multicolumn{2}{c}{H2O} & \multicolumn{2}{c}{EPIC-KITCHENS-100} \\
\cmidrule(lr){3-4}\cmidrule(lr){5-6}
Task & Comparator & $\Delta$ & Envelope & $\Delta$ & Envelope \\ \midrule
Recognition & Core & +4.95 & $[0.95,\,8.95]$ & +3.12 & $[1.52,\,4.72]$ \\
 & Random-RT & +3.31 & $[-1.24,\,7.86]$ & +2.54 & $[0.60,\,4.48]$ \\
 & Noncontextual & +2.07 & $[-1.84,\,5.98]$ & +1.55 & $[-0.24,\,3.34]$ \\
 & \cmip{} & +1.56 & $[-2.58,\,5.70]$ & +0.86 & $[-0.96,\,2.68]$ \\
 & Static-RT & -0.26 & $[-4.12,\,3.60]$ & -0.14 & $[-1.67,\,1.39]$ \\
\midrule
Anticipation & Core & -- & -- & +2.62 & $[1.24,\,4.00]$ \\
 & Random-RT & -- & -- & +2.22 & $[0.79,\,3.65]$ \\
 & \cmip{} & -- & -- & +0.71 & $[-0.56,\,1.98]$ \\
 & Static-RT & -- & -- & -0.13 & $[-1.35,\,1.09]$ \\
\bottomrule\end{tabular}
\end{table}

\FloatBarrier
\subsection{Action anticipation}
\label{sec:anticipation}
The one-second gap excludes all observations of the target action. Under this constraint, useful evidence must come from the preceding interaction. In Table~\ref{tab:anticip}, the action Recall@5 of 13.08\% is 2.62 pp above Core, 0.71 pp above the \cmip{} and 0.13 pp below Static-RT. The noun score is particularly sensitive to the information available before onset.

\begin{table}[!htbp]
\centering\footnotesize
\setlength{\tabcolsep}{5pt}\renewcommand{\arraystretch}{1.12}
\caption{EPIC class-mean Recall@5 (\%) with seed SDs. The observation window ends one second before action onset.}
\label{tab:anticip}
\begin{tabular}{lrrr}\toprule
Method & Verb & Noun & Action \\ \midrule
Core & 24.38 $\pm$ 0.91 & 25.72 $\pm$ 0.86 & 10.46 $\pm$ 0.62 \\
Random-RT & 24.96 $\pm$ 0.88 & 26.14 $\pm$ 0.85 & 10.86 $\pm$ 0.66 \\
Static-R & 26.12 $\pm$ 0.83 & 27.36 $\pm$ 0.78 & 11.83 $\pm$ 0.57 \\
Static-RT & 27.81 $\pm$ 0.75 & 28.64 $\pm$ 0.72 & 13.21 $\pm$ 0.49 \\
Adaptive-R & 26.43 $\pm$ 0.81 & 27.58 $\pm$ 0.76 & 12.04 $\pm$ 0.54 \\
\cmip{} & 26.72 $\pm$ 0.79 & 27.91 $\pm$ 0.74 & 12.37 $\pm$ 0.53 \\
Adaptive-eSEC & 27.64 $\pm$ 0.73 & 28.47 $\pm$ 0.69 & 13.08 $\pm$ 0.47 \\
\bottomrule\end{tabular}
\end{table}

For context, the published RU-LSTM baseline uses richer visual observations. Its validation verb, noun and action class-mean Recall@5 values are 27.76, 30.76 and 14.04\%, respectively. The corresponding test values are 25.25, 26.69 and 11.19\%~\cite{damen2022epic}. The descriptive contrasts in Table~\ref{tab:paired_targets} concern internal models evaluated on the same eligible segments.

\FloatBarrier
\subsection{Effectiveness of the learned refinement policy}
\label{sec:policy_results}
The central question is whether the policy can predict which evidence will help before observing it. We distinguish the value of choosing a relation on a fixed support, the quality of the complete decision at a common state and the effect of following the policy over an entire clip.

\sectlead{Choosing a relation at equal cost}
Each of the 1,944 H2O contexts in Section~\ref{sec:context_utility} offers four alternative families on the same pair and interval. Every option attempts RT, so both cost penalties cancel in the gain differences. In Table~\ref{tab:policy}, the mean gain from always choosing speed is 0.085 nats and the oracle gain is 0.145 nats. The learned gain of 0.128 nats closes $(0.128-0.085)/(0.145-0.085)=71.7\%$ of the gap at displayed precision. This experiment isolates family selection. The pair and event are supplied to every policy.

\begin{table}[!htbp]
\centering\footnotesize\setlength{\tabcolsep}{4pt}
\caption{Forced-RT selection on the H2O contexts. Regret and gap closure use displayed gains. The reference for gap closure is fixed speed.}\label{tab:policy}
\begin{tabular}{lrrr}\toprule
Policy & Gain (nats) & Regret (nats) & Oracle gap closed (\%) \\ \midrule
Uniform & 0.073 & 0.072 & $-20.0$ \\
Fixed speed & 0.085 & 0.060 & 0 \\
Noncontextual & 0.096 & 0.049 & 18.3 \\
\cmip{} & 0.107 & 0.038 & 36.7 \\
Learned & 0.128 & 0.017 & 71.7 \\
Oracle & 0.145 & 0.000 & 100 \\
\bottomrule\end{tabular}\end{table}

\sectlead{Choosing a pair, event and mode}
The full decision is more restrictive. A policy can select the right family but query it on the wrong pair or at an uninformative stage. The H2O family agreement of 73.2\% falls to 50.8\% when all four components must agree. The EPIC values are 67.5\% and 43.2\% (Table~\ref{tab:policy_diag}). For the same selected query, mode F1 measures whether the extra temporal gain justifies its penalty. The frequency with which a split is accepted is assessed independently in Section~\ref{sec:structural_results}.

\begin{table}[!htbp]
\centering\footnotesize\setlength{\tabcolsep}{4pt}
\caption{One-step diagnostics for Adaptive-eSEC. MAE and regret are in nats. Rank correlation is unitless. All other entries are percentages.}\label{tab:policy_diag}
\begin{tabular}{lrr}\toprule
Metric & H2O & EPIC \\ \midrule
MAE $g_R$ & 0.036 & 0.043 \\
MAE $g_T$ & 0.021 & 0.027 \\
Spearman correlation & 0.71 & 0.63 \\
Beneficial selections (\%) & 82.4 & 76.8 \\
Family agreement (\%) & 73.2 & 67.5 \\
Pair agreement (\%) & 78.1 & 71.3 \\
Event agreement (\%) & 69.4 & 63.8 \\
Exact joint agreement (\%) & 50.8 & 43.2 \\
Harmful selections (\%) & 12.1 & 16.7 \\
Neutral selections (\%) & 5.5 & 6.5 \\
Mode F1 (\%) & 74.6 & 68.2 \\
STOP accuracy (\%) & 81.3 & 76.1 \\
Net regret & 0.024 & 0.031 \\
\bottomrule\end{tabular}\end{table}

\begin{table}[!htbp]
\centering\footnotesize\setlength{\tabcolsep}{4pt}
\caption{One-step selection on common states. Joint agreement is conditional on a positive oracle decision. Beneficial and harmful percentages are conditional on acquisition. Regret is in nats. The uniform entries for expected joint agreement are analytical upper bounds, rounded upward where necessary. Oracle entries follow by definition.}
\label{tab:joint_compare}
\begin{tabular}{llrrrr}\toprule
Dataset & Policy & Joint (\%) & Beneficial (\%) & Harmful (\%) & Regret \\ \midrule
H2O & Uniform & $\leq 5.000$ & 60.3 & 30.2 & .073 \\
 & Fixed family & 19.6 & 64.7 & 25.8 & .060 \\
 & Noncontextual & 27.9 & 70.2 & 21.4 & .048 \\
 & \cmip{} & 39.1 & 74.6 & 18.3 & .036 \\
 & Adaptive-eSEC & 50.8 & 82.4 & 12.1 & .024 \\
 & Oracle & 100 & 100 & 0 & 0 \\ \midrule
EPIC & Uniform & $\leq 7.143$ & 53.2 & 37.2 & .082 \\
 & Fixed family & 16.4 & 59.5 & 31.1 & .071 \\
 & Noncontextual & 23.8 & 64.1 & 27.4 & .058 \\
 & \cmip{} & 34.6 & 70.3 & 23.2 & .044 \\
 & Adaptive-eSEC & 43.2 & 76.8 & 16.7 & .031 \\
 & Oracle & 100 & 100 & 0 & 0 \\
\bottomrule\end{tabular}\end{table}

The uniform reference in Table~\ref{tab:joint_compare} has an analytical check. Given a unique reference decision after tie breaking and $Q$ feasible queries, its conditional probability of matching a positive oracle decision is $1/(2Q)$. The common pool has at most two prior acquisitions. On any affordable event of eligible length, those acquisitions have touched at most two of the $A_+$ supplementary rows. Thus $Q\geq A_+-2$ whenever a positive option exists, giving upper bounds of $1/20$ on H2O and $1/14$ on EPIC. These bounds apply to the expected agreement of the uniform joint policy. They do not constrain a finite sample of random draws or a different policy limited to RT.

The learned and noncontextual policies share the same supervised targets. Their regret differences of 0.024 nats on H2O and 0.027 nats on EPIC quantify the contribution of contextual features on these common states. A decision with a small regret may disagree with the oracle when two alternatives have nearly identical utility. Harmful selections remain possible even when the gain prediction is positive. 

\sectlead{Sequential behavior}
Once the policy changes the partition, later decisions face different candidate sets. The greedy oracle in Table~\ref{tab:policy_task} is a label-informed diagnostic for this setting. Adaptive-eSEC trails this reference by 1.49 pp on H2O and 1.24 pp on EPIC. The costs differ slightly. These full-trajectory comparisons are at comparable, rather than exactly matched, realized costs.

\begin{table}[!htbp]
\centering\footnotesize\setlength{\tabcolsep}{4pt}
\caption{Full trajectories at the primary budget. Costs denote percentages of all supplementary entries. The greedy oracle uses labels and serves only as a reference.}\label{tab:policy_task}
\begin{tabular}{lrrrr}\toprule
Policy & H2O F1 (\%) & Cost (\%) & EPIC F1 (\%) & Cost (\%) \\ \midrule
Random-RT & 65.81 & 23.2 & 21.94 & 24.6 \\
Fixed family & 66.48 & 23.5 & 22.70 & 24.9 \\
Noncontextual & 67.05 & 23.3 & 22.93 & 24.8 \\
\cmip{} & 67.56 & 23.4 & 23.62 & 24.7 \\
Adaptive-eSEC & 69.12 & 23.4 & 24.48 & 24.8 \\
Greedy oracle & 70.61 & 23.6 & 25.72 & 25.0 \\
\bottomrule\end{tabular}\end{table}

\begin{table}[!htbp]
\centering\footnotesize\setlength{\tabcolsep}{4pt}
\caption{Exact agreement (\%) and net regret (nats) with and without contextual features. The noise rows use $\beta=0.50$ and the coordinate units of each dataset.}
\label{tab:policy_stress}
\begin{tabular}{llrrrr}\toprule
Dataset & Condition & \multicolumn{2}{c}{Joint agreement} & \multicolumn{2}{c}{Regret} \\
 & & Context & Noncontext & Context & Noncontext \\ \midrule
H2O & Clean, $\beta=.50$ & 50.8 & 27.9 & .024 & .048 \\
 & Clean, $\beta=.10$ & 47.5 & 28.4 & .021 & .040 \\
 & Noise .01 m & 44.3 & 25.1 & .033 & .052 \\
EPIC & Clean, $\beta=.50$ & 43.2 & 23.8 & .031 & .058 \\
 & Clean, $\beta=.10$ & 40.6 & 24.2 & .027 & .049 \\
 & Noise .01 diag. & 36.9 & 21.4 & .040 & .064 \\
\bottomrule\end{tabular}\end{table}

A tighter budget changes the set of affordable choices, and noise can change the ledger itself. In Table~\ref{tab:policy_stress}, the oracle is recomputed within each condition. Lower regret at a smaller budget can reflect fewer worthwhile alternatives. Similarly, early-state scores cannot establish the accuracy of predictions at decisions four and five. The depth analysis in Section~\ref{sec:config} is needed for that claim.

\begin{table}[!htbp]
\centering\footnotesize\setlength{\tabcolsep}{4pt}
\caption{Joint agreement (\%) by oracle stage and pair, and by selected verbs. The two verb names refer to H2O and EPIC, respectively. LH and RH denote the left and right hands, and O the object.}
\label{tab:policy_context_strata}
\begin{tabular}{llrrrr}\toprule
 & & \multicolumn{2}{c}{H2O} & \multicolumn{2}{c}{EPIC} \\
Axis & Stratum & Context & Noncontext & Context & Noncontext \\ \midrule
Stage & Early & 46.2 & 25.8 & 39.0 & 22.0 \\
 & Middle & 56.0 & 30.2 & 48.1 & 25.5 \\
 & Late & 50.2 & 27.7 & 42.5 & 23.9 \\ \midrule
Pair & LH--O & 51.4 & 28.0 & 41.8 & 24.1 \\
 & RH--O & 54.3 & 29.7 & 47.1 & 25.3 \\
 & LH--RH & 46.7 & 26.0 & 40.7 & 22.0 \\ \midrule
Verb & Pour / take & 58.2 & 31.0 & 46.0 & 26.0 \\
 & Read / put & 39.1 & 23.2 & 44.4 & 24.2 \\
 & Open / open & 51.3 & 28.6 & 40.1 & 22.5 \\
\bottomrule\end{tabular}\end{table}

In Table~\ref{tab:policy_context_strata}, the contextual policy has its largest stage advantage in the middle third on both datasets. On H2O, joint agreement for \emph{read} is appreciably below that for \emph{pour}. The stage and pair summaries each use equal weights across their three bins; benchmark aggregation uses observed state weights. The listed verbs form a selected subset and do not partition the full sample.

\subsection{Structural contribution}
\label{sec:structural_results}
A gain following an RT query can come from the additional relation, a greater number of events, or the location of the new boundary. Table~\ref{tab:structure_both} holds the entire acquired ledger fixed. The order-aware arm retains temporal information within each event. The grid and random-valid arms also match the number of events in each core interval.

\begin{table}[!htbp]
\centering\footnotesize\setlength{\tabcolsep}{4pt}
\caption{All-clip replay of identical acquired entries. Macro-F1 is in percent. The two count controls match the number of events in each clip.}\label{tab:structure_both}
\begin{tabular}{lrrrr}\toprule
Strategy & H2O F1 & Events & EPIC F1 & Events \\ \midrule
Fixed & 66.88 & 3.20 & 22.91 & 3.10 \\
Order-aware fixed & 67.36 & 3.20 & 23.23 & 3.10 \\
Random valid & 67.77 & 4.12 & 23.57 & 3.84 \\
Even grid & 67.51 & 4.12 & 23.40 & 3.84 \\
Adaptive replay & 69.12 & 4.12 & 24.48 & 3.84 \\
\bottomrule\end{tabular}\end{table}

Relative to fixed replay, the gains are 2.24 pp on H2O and 1.57 pp on EPIC. Relative to the grid they fall to 1.61 and 1.08 pp, and relative to random-valid boundaries to 1.35 and 0.91 pp. The H2O point differences exceed the 1 pp reference against both count-matched controls. On EPIC, the grid contrast exceeds this reference, whereas the random-valid contrast falls short. Thus the observed benefit of adaptive boundary placement is smaller under the EPIC observation interface; the data reported here do not establish an inferential advantage over either count-matched control.

\begin{table}[!htbp]
\centering\footnotesize\setlength{\tabcolsep}{4pt}
\caption{Clip shares (\%) by number of accepted cuts and mean NLL reduction against fixed replay (nats). The last row gives the mean cut count and mean gain across all clips. A dash indicates an empty stratum.}
\label{tab:split_counts}
\begin{tabular}{lrrrr}\toprule
Accepted & H2O share & H2O gain & EPIC share & EPIC gain \\ \midrule
0 & 35 & .000 & 46 & .000 \\
1 & 44 & .055 & 37 & .043 \\
2 & 15 & .083 & 14 & .065 \\
3 & 6 & .100 & 3 & .080 \\
4--5 & 0 & -- & 0 & -- \\ \midrule
Mean splits / NLL gain & .92 & .043 & .74 & .027 \\
\bottomrule\end{tabular}\end{table}

The mean RT attempt count per H2O clip is 2.10, comprising 0.92 accepted and 1.18 rejected attempts. For EPIC, 1.85 attempts comprise 0.74 accepted and 1.11 rejected. The acceptance fractions are 43.8\% and 40.0\%, whereas the fractions of clips with any accepted split in Table~\ref{tab:split_counts} are 65\% and 54\%. Each accepted split adds one event, accounting for the changes from 3.20 to 4.12 and from 3.10 to 3.84 events. Rejected attempts contribute zero temporal gain but still incur the RT penalty.

Negative $g_T$ occurs in 7\% and 10\% of accepted policy attempts, respectively. Final-ledger NLL reductions against fixed replay are 0.072 nats for \emph{pour} and 0.012 for \emph{read} on H2O, and 0.041 for \emph{put} and 0.025 for \emph{take} on EPIC. These per-clip contrasts differ from the immediate, one-query gains below. An all-clip comparison retains unchanged partitions, while an accepted-only comparison conditions on a policy outcome.

\FloatBarrier
\subsection{Context-dependent relational utility}
\label{sec:context_utility}
The utility of a relation depends on the evidence already available. To examine this dependence without restricting attention to the choices made by the policy, the E7 comparison crosses 36 H2O action labels, three event stages, three entity pairs and six contexts per combination. This yields 1,944 common states, 7,776 singleton interventions and 11,664 two-family comparisons. The four alternatives within each state have the same baseline loss and support, averaging 16.57 attempted samples per query. Appendix~\ref{sec:full_context_results} retains all action and context summaries.

\begin{table*}[!htbp]
\centering\footnotesize
\setlength{\tabcolsep}{6pt}\renewcommand{\arraystretch}{1.12}
\caption{Singleton gains (nats) over 1,944 contexts per row. Rejected splits contribute zero temporal gain. Means are rounded independently.}
\label{tab:utility}
\begin{tabular}{lrrrrr}\toprule
Relation & $\overline g_R$ & $\overline g_T$ & $\overline{g_R+g_T}$ & $g_R<0$ (\%) & Split (\%) \\ \midrule
$u_x$ & 0.054 & 0.018 & 0.073 & 19.7 & 29.5 \\
$u_y$ & 0.058 & 0.021 & 0.079 & 15.8 & 34.4 \\
$u_z$ & 0.040 & 0.014 & 0.055 & 21.0 & 24.7 \\
$\|\mathbf u\|_2$ & 0.061 & 0.024 & 0.085 & 11.5 & 38.3 \\
\bottomrule\end{tabular}
\end{table*}

\begin{figure*}[!htbp]
\centering
\includegraphics[width=.98\textwidth]{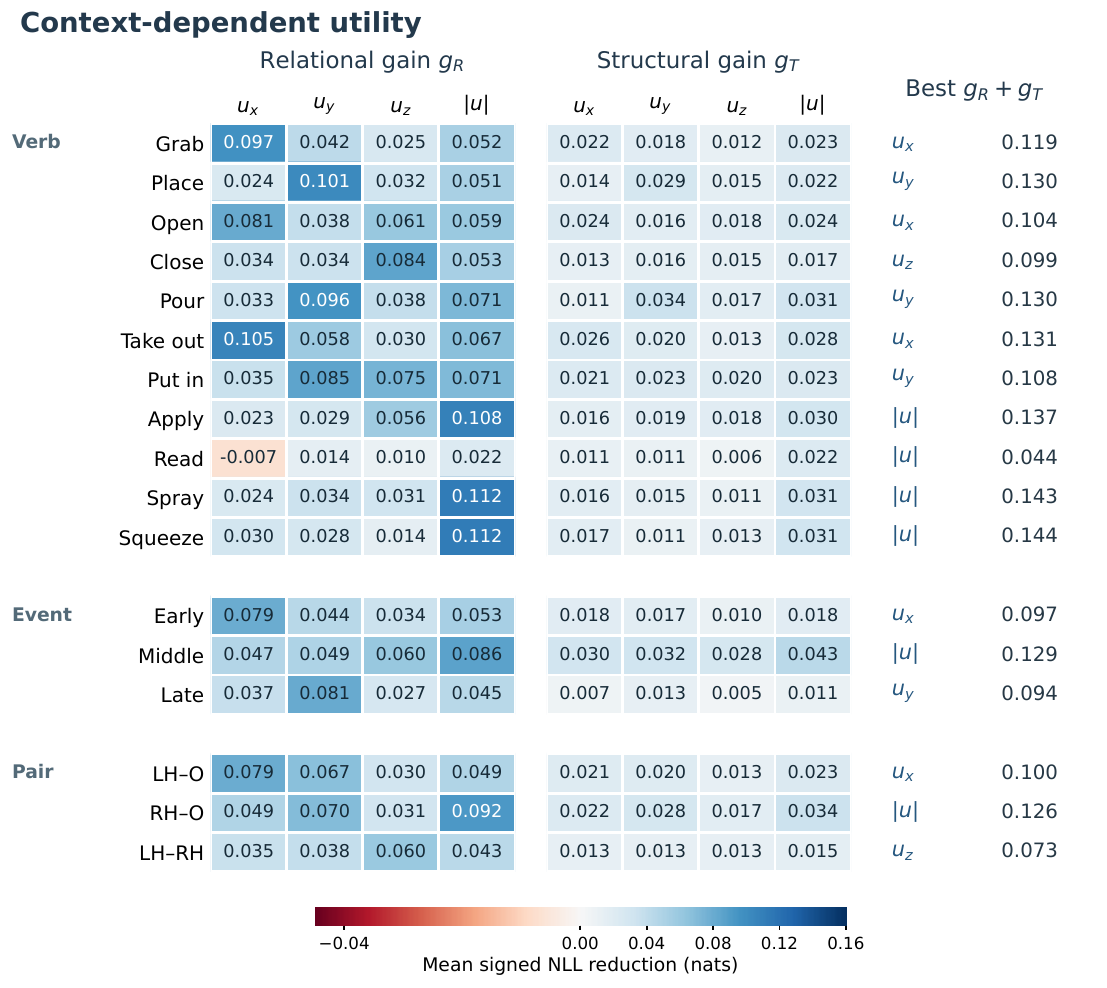}
\caption{H2O utility comparison. The two heat maps show relational and incremental structural gain in nats. The final column identifies the highest mean total gain in each stratum. LH and RH denote the left and right hands, and O the object.}
\label{fig:e7_context}
\end{figure*}

\sectlead{Class, time and entity pair}
Speed has the largest average total gain in Table~\ref{tab:utility}, yet the preferred family varies in Fig.~\ref{fig:e7_context}. Horizontal motion has the largest gain for \emph{grab} and \emph{take out} (0.119 and 0.131 nats), and vertical motion for \emph{place} and \emph{pour} (both about 0.130). Depth is most informative for \emph{close} (0.099). Speed leads for \emph{apply}, \emph{spray} and \emph{squeeze} (0.137, 0.143 and 0.144). The best gain for \emph{read} is only 0.044 nats, and its horizontal relational gain is negative. These directional effects depend on the chosen axes and initial evidence.

The preferred family changes from $u_x$ early (0.097 nats) to speed in the middle (0.129) and $u_y$ late (0.094). The strongest means for left hand--object, right hand--object and hand--hand are 0.100, 0.126 and 0.073 nats, respectively, for $u_x$, speed and $u_z$. Interpreting these differences requires common support and coverage. A longer visible interval or a more reliable track can change a gain independently of the semantic role of the pair.

\sectlead{Interactions}
The fixed-partition comparison in Eq.~\eqref{eq:relation_interaction} separates complementarity from overlap between discretized cues. In Table~\ref{tab:interaction}, adding two directional components can yield a larger gain than the sum of their separate gains. Adding speed alongside a component often has a smaller joint gain than the sum. A negative interaction is compatible with a positive joint improvement.

\begin{table*}[!htbp]
\centering\footnotesize
\setlength{\tabcolsep}{5pt}\renewcommand{\arraystretch}{1.12}
\caption{Fixed-partition interactions over 1,944 paired contexts per row. Gains are in nats, with interactions computed before rounding. The last column is the percentage of negative interactions.}
\label{tab:interaction}
\begin{tabular}{lrrrr}\toprule
Relation pair & $\overline{F(\{A\})+F(\{B\})}$ & $\overline{F(\{A,B\})}$ & $\overline{\mathcal I_{AB}}$ & $\mathcal I_{AB}<0$ (\%) \\ \midrule
$u_x$ + $u_y$ & 0.112 & 0.132 & +0.019 & 14.3 \\
$u_x$ + $u_z$ & 0.095 & 0.106 & +0.012 & 24.5 \\
$u_x$ + $\|\mathbf u\|_2$ & 0.116 & 0.099 & -0.017 & 83.2 \\
$u_y$ + $u_z$ & 0.098 & 0.122 & +0.023 & 9.6 \\
$u_y$ + $\|\mathbf u\|_2$ & 0.119 & 0.098 & -0.021 & 88.0 \\
$u_z$ + $\|\mathbf u\|_2$ & 0.102 & 0.090 & -0.011 & 74.9 \\
\bottomrule\end{tabular}
\end{table*}

\begin{table*}[!htbp]
\centering\footnotesize
\setlength{\tabcolsep}{4.5pt}\renewcommand{\arraystretch}{1.12}
\caption{Temporal gains in nats for 2,592 queries per stratum. The last column conditions on accepted splits. Each axis summarizes the same set of queries.}
\label{tab:struct_context}
\begin{tabular}{llrrrr}\toprule
Axis & Stratum & Split (\%) & $\overline g_T$ all & $\overline g_T$ accepted & Negative accepted (\%) \\ \midrule
Event & Early & 29.0 & 0.016 & 0.054 & 5.7 \\
 & Middle & 43.6 & 0.033 & 0.076 & 1.9 \\
 & Late & 22.6 & 0.009 & 0.040 & 12.6 \\
\midrule
Pair & Left hand--object & 32.6 & 0.019 & 0.059 & 5.6 \\
 & Right hand--object & 35.6 & 0.025 & 0.071 & 2.5 \\
 & Hand--hand & 27.0 & 0.013 & 0.050 & 9.9 \\
\bottomrule\end{tabular}
\end{table*}

\sectlead{Structural opportunities}
The middle third has the highest acceptance frequency (43.6\%) and an all-query temporal gain of 0.033 nats, compared with 0.076 conditional on acceptance. Across the queries, 31.7\% accept a split, with all-query and accepted-only gains of 0.019 and 0.061 nats. Of the accepted splits, 5.6\% have negative temporal gain. These are exhaustive candidate summaries, whereas Section~\ref{sec:structural_results} conditions on the policy's own trajectory.

An oracle in the forced-family comparison departs from speed in 71.5\% of contexts, with approximately 0.06 nats of potential improvement over fixed speed. This describes the opportunity for a context-sensitive decision. The fraction a learned policy captures is the distinct question addressed by Section~\ref{sec:policy_results}.

\FloatBarrier
\subsection{Acquisition and computational efficiency}
\label{sec:efficiency}
\begin{figure}[!htbp]
\centering\includegraphics[width=\linewidth]{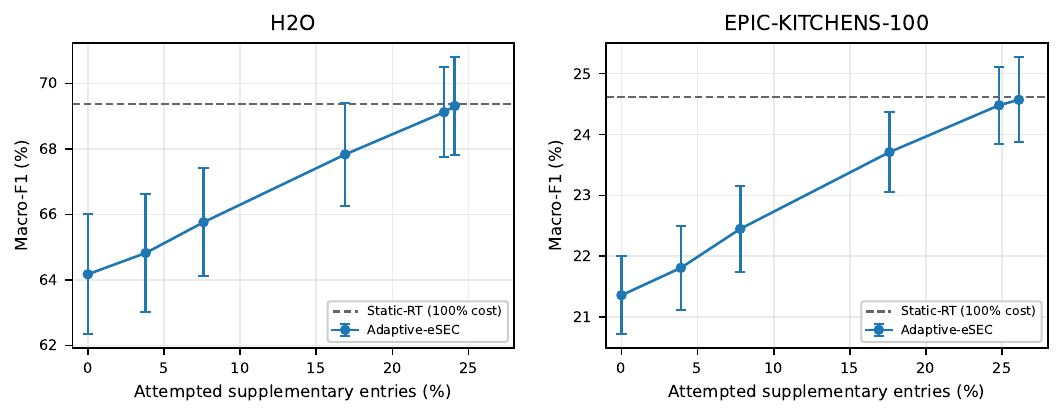}
\caption{Performance versus attempted supplementary entries. Error bars represent seed SDs. The dashed reference is the score of exhaustive Static-RT at 100\% acquisition, beyond the displayed cost range.}
\label{fig:budget_curves}
\end{figure}

The budget sweep in Tables~\ref{tab:budget} and~\ref{tab:epic_budget} and Fig.~\ref{fig:budget_curves} distinguishes the nominal ceiling from the fraction of entries actually queried. At the primary ceiling of 50\%, Adaptive-eSEC uses 23.4\% and 24.8\% of exhaustive acquisition, reductions of 76.6\% and 75.2\%. The corresponding Macro-F1 gaps to Static-RT are $-0.26$ and $-0.14$ pp. Both operating points satisfy the descriptive 1 pp performance tolerance and 50\% acquisition reference. These are descriptive comparisons under Section~\ref{sec:stats}.

\begin{table}[!htbp]
\centering\footnotesize
\setlength{\tabcolsep}{5pt}\renewcommand{\arraystretch}{1.12}
\caption{H2O acquisition bounds and operating points (\%). The upper bound is analytical. Cost and Macro-F1 with seed SD are reported for each ceiling.}
\label{tab:budget}
\begin{tabular}{lrrr}\toprule
Budget (\%) & Cost bound (\%) & Acquisition cost (\%) & Macro-F1 (\%) \\ \midrule
0 & 0 & 0 & 64.17 $\pm$ 1.83 \\
5 & 0--5 & 3.8 & 64.82 $\pm$ 1.79 \\
10 & 0--10 & 7.6 & 65.76 $\pm$ 1.65 \\
25 & 0--25 & 16.9 & 67.83 $\pm$ 1.58 \\
50 & 0--$41.\overline{6}$ & 23.4 & 69.12 $\pm$ 1.37 \\
100 & 0--$41.\overline{6}$ & 24.1 & 69.31 $\pm$ 1.49 \\
\bottomrule\end{tabular}
\end{table}

\begin{table}[!htbp]
\centering\footnotesize\setlength{\tabcolsep}{4pt}
\caption{EPIC acquisition ratio and action Macro-F1 with seed SD (\%).}\label{tab:epic_budget}
\begin{tabular}{lrr}\toprule
Budget & Cost & Macro-F1 \\ \midrule
0 & 0 & 21.36 $\pm$ 0.64 \\
5 & 3.9 & 21.81 $\pm$ 0.69 \\
10 & 7.8 & 22.45 $\pm$ 0.71 \\
25 & 17.6 & 23.71 $\pm$ 0.66 \\
50 & 24.8 & 24.48 $\pm$ 0.63 \\
100 & 26.1 & 24.57 $\pm$ 0.70 \\
\bottomrule\end{tabular}\end{table}

For H2O, $K_{\max}/A_+=5/12$ in Eq.~\eqref{eq:acquisition_fraction_bound}. The nominal 50\% and 100\% budgets therefore allow the same feasible trajectories. Their different operating points can arise through the remaining-budget feature. Holding that feature fixed between the two runs must give identical deterministic trajectories with shared weights and tie order. This is a useful implementation check. EPIC has nine supplementary rows and a five-query upper bound of $5/9$, so its 50\% ceiling can still constrain feasibility. On both datasets the exhaustive controls bypass the query cap.

\begin{table}[!htbp]
\centering\footnotesize\setlength{\tabcolsep}{3pt}
\caption{Post-observation resource profile. Latency gives mean, median and quartile endpoints (ms). Memory is peak allocated MiB. Model sizes are analytical counts in thousands. Queries and events are clip means.}
\label{tab:runtime}
\begin{tabular}{lrrrrrrr}\toprule
Method & Mean & Median & Q1--Q3 & MiB & Params & Queries & Events \\ \midrule
\multicolumn{8}{l}{H2O} \\
Core & 2.8 & 2.5 & 2.0--3.2 & 18 & 34.6 & 0 & 3.20 \\
Static-RT & 5.9 & 5.4 & 4.1--6.9 & 23 & 34.6 & 0 & 5.80 \\
Random-RT & 8.2 & 7.6 & 5.9--10.0 & 24 & 34.6 & 4.3 & 4.10 \\
Fixed family & 7.8 & 7.2 & 5.5--9.3 & 24 & 34.6 & 4.3 & 4.06 \\
Noncontextual & 11.4 & 10.6 & 8.0--13.5 & 26 & 62.2 & 4.3 & 4.05 \\
\cmip{} & 10.8 & 10.1 & 7.7--12.9 & 25 & 62.2 & 4.2 & 4.02 \\
Adaptive-eSEC & 12.6 & 11.8 & 8.9--15.0 & 27 & 62.2 & 4.4 & 4.12 \\ \midrule
\multicolumn{8}{l}{EPIC-KITCHENS-100} \\
Core & 3.1 & 2.8 & 2.2--3.6 & 19 & 58.0 & 0 & 3.10 \\
Static-RT & 6.3 & 5.8 & 4.4--7.5 & 24 & 58.0 & 0 & 5.20 \\
Random-RT & 8.9 & 8.1 & 6.2--10.8 & 25 & 58.0 & 4.1 & 3.82 \\
Fixed family & 8.3 & 7.7 & 5.8--10.0 & 25 & 58.0 & 4.0 & 3.74 \\
Noncontextual & 12.1 & 11.3 & 8.7--14.4 & 29 & 131.9 & 4.0 & 3.70 \\
\cmip{} & 11.6 & 10.7 & 8.2--13.8 & 28 & 131.9 & 3.9 & 3.72 \\
Adaptive-eSEC & 13.8 & 12.9 & 9.8--16.4 & 30 & 131.9 & 4.1 & 3.84 \\
\bottomrule\end{tabular}\end{table}

The standard biased GRU and dense encoders contain 32,224 parameters before the task heads. The readout adds $65C$ parameters, giving 34,564 on H2O and 58,029 on EPIC. The two-output estimator adds $128(177+C)+386$ parameters, or 27,650 and 73,858. The resulting totals are 62,214 and 131,887. These counts follow the stated architecture without perception or object-category embeddings.

Table~\ref{tab:runtime} shows the cost of repeated inference. The mean latency rises from 5.9 to 12.6 ms on H2O and from 6.3 to 13.8 ms on EPIC when moving from Static-RT to Adaptive-eSEC. Shared geometric computations can make exhaustive evaluation efficient. The resource under study is the number of supplementary entries accessed. The acquisition ratio should therefore not be interpreted as a proportional reduction in execution time.

\FloatBarrier
\subsection{Robustness and faithfulness}
\label{sec:robustness}
Missing slots remove evidence, whereas geometric noise and contact flips can create misleading evidence. The relevant contrast is each method's deterioration from its own clean reference. At 30\% missingness, the H2O drops are 12.38 pp for Adaptive-eSEC and 15.25 pp for Static-RT. The corresponding EPIC drops are 5.28 and 6.62 pp (Table~\ref{tab:robust}).

\begin{table}[!htbp]
\centering\footnotesize\setlength{\tabcolsep}{4pt}\renewcommand{\arraystretch}{1.10}
\caption{Action Macro-F1 (\%) with seed SDs under random loss of valid slot observations.}
\label{tab:robust}
\begin{tabular}{lrrrr}\toprule
Method & Clean & 10\% & 20\% & 30\% \\ \midrule
\multicolumn{5}{l}{H2O} \\
Core & 64.17 $\pm$ 1.83 & 61.82 $\pm$ 1.95 & 57.34 $\pm$ 2.12 & 51.63 $\pm$ 2.36 \\
Static-R & 67.24 $\pm$ 1.56 & 64.28 $\pm$ 1.72 & 59.17 $\pm$ 1.91 & 53.26 $\pm$ 2.15 \\
Static-RT & 69.38 $\pm$ 1.72 & 65.81 $\pm$ 1.89 & 60.42 $\pm$ 2.03 & 54.13 $\pm$ 2.24 \\
Adaptive-eSEC & 69.12 $\pm$ 1.37 & 66.37 $\pm$ 1.55 & 62.08 $\pm$ 1.76 & 56.74 $\pm$ 1.98 \\ \midrule
\multicolumn{5}{l}{EPIC-KITCHENS-100} \\
Core & 21.36 $\pm$ .64 & 19.70 $\pm$ .73 & 17.80 $\pm$ .85 & 15.40 $\pm$ .97 \\
Static-R & 23.18 $\pm$ .72 & 21.44 $\pm$ .76 & 19.28 $\pm$ .88 & 16.91 $\pm$ 1.01 \\
Static-RT & 24.62 $\pm$ .58 & 22.60 $\pm$ .69 & 20.50 $\pm$ .83 & 18.00 $\pm$ .94 \\
Adaptive-eSEC & 24.48 $\pm$ .63 & 22.90 $\pm$ .67 & 21.20 $\pm$ .77 & 19.20 $\pm$ .89 \\
\bottomrule\end{tabular}\end{table}

\begin{table}[!htbp]
\centering\footnotesize\setlength{\tabcolsep}{4pt}
\caption{Action Macro-F1 (\%) with seed SDs under coordinate noise, contiguous gaps and flipped contact evidence. Only valid binary contacts can be flipped.}
\label{tab:corrupt}
\begin{tabular}{llrrr}\toprule
Dataset & Perturbation & Core & Static-RT & Adaptive-eSEC \\ \midrule
H2O & Noise .005 m & 62.3 $\pm$ 1.9 & 66.7 $\pm$ 1.8 & 67.5 $\pm$ 1.5 \\
 & Noise .01 m & 59.8 $\pm$ 2.0 & 63.1 $\pm$ 1.9 & 65.2 $\pm$ 1.7 \\
 & Noise .02 m & 54.1 $\pm$ 2.3 & 57.8 $\pm$ 2.2 & 59.9 $\pm$ 2.0 \\
 & Gap .2 s & 61.8 $\pm$ 1.9 & 66.1 $\pm$ 1.8 & 66.9 $\pm$ 1.6 \\
 & Gap .5 s & 57.9 $\pm$ 2.1 & 61.5 $\pm$ 2.0 & 63.4 $\pm$ 1.8 \\
 & Gap .8 s & 53.4 $\pm$ 2.4 & 57.3 $\pm$ 2.2 & 59.2 $\pm$ 2.0 \\ \midrule
EPIC & Noise .005 diag. & 20.5 $\pm$ .7 & 23.4 $\pm$ .7 & 23.7 $\pm$ .7 \\
 & Noise .01 diag. & 19.4 $\pm$ .8 & 21.9 $\pm$ .8 & 22.7 $\pm$ .7 \\
 & Noise .02 diag. & 17.2 $\pm$ .9 & 19.5 $\pm$ .9 & 20.1 $\pm$ .8 \\
 & Gap .2 s & 20.2 $\pm$ .7 & 23.0 $\pm$ .7 & 23.4 $\pm$ .7 \\
 & Gap .5 s & 18.8 $\pm$ .9 & 21.1 $\pm$ .9 & 22.0 $\pm$ .8 \\
 & Gap .8 s & 16.9 $\pm$ 1.0 & 18.9 $\pm$ .9 & 19.8 $\pm$ .9 \\
 & Contact flips 5\% & 20.9 $\pm$ .7 & 24.0 $\pm$ .6 & 24.1 $\pm$ .7 \\
 & Contact flips 10\% & 20.5 $\pm$ .7 & 23.4 $\pm$ .7 & 23.8 $\pm$ .7 \\
 & Contact flips 20\% & 19.7 $\pm$ .8 & 22.2 $\pm$ .8 & 23.0 $\pm$ .7 \\
 & Contact flips 30\% & 18.7 $\pm$ .9 & 21.0 $\pm$ .9 & 21.8 $\pm$ .8 \\
\bottomrule\end{tabular}\end{table}

In Table~\ref{tab:corrupt}, an interruption can suppress several successive confirmations because the lag and persistence windows must be rebuilt. Contact corruption is confined to EPIC, where the interface supplies a binary proxy. For the separate VISOR diagnostic, precision of 83\% and recall of 76\% among decided pairs imply 79.3\% F1. With decision coverage of 68\%, conditional F1 alone would leave many annotations unassessed. Recall including missed positives requires their actual count.

\clearpage
\begin{table}[!htbp]
\centering\footnotesize\setlength{\tabcolsep}{4pt}
\caption{Action Macro-F1 (\%) on a common eligible subset.}
\label{tab:faith}
\begin{tabular}{llrr}\toprule
Partition & Intervention & H2O & EPIC \\ \midrule
Intact & No removal & 69.12 & 24.48 \\
Fixed final & Matched random removal & 68.02 & 23.70 \\
 & Selected removal & 66.54 & 22.70 \\
Recomputed & Matched random removal & 67.54 & 23.41 \\
 & Selected removal & 65.83 & 22.10 \\
Core & Query identity only & 64.60 & 21.59 \\
\bottomrule\end{tabular}\end{table}

\sectlead{Dependence on selected evidence}
Table~\ref{tab:faith} compares removal of the highest-scoring acquired query with a matched random removal on the same eligible clips. With the final partition fixed, the extra performance loss from targeted removal is 1.48 pp on H2O and 1.00 pp on EPIC. Reconstructing the partition increases the gaps to 1.71 and 1.31 pp. The gap under fixed boundaries indicates that the predictor uses the values of the selected evidence. Allowing boundaries to change also captures structural dependence. Neither intervention identifies a physical causal effect of a relation on the action.

\subsection{Sensitivity analysis}
\label{sec:sensitivity}
Table~\ref{tab:sensitivity} examines the number of queries, the split threshold and persistence at the primary budget. Increasing the cap from three to five queries adds 1.27 pp on H2O and 1.09 pp on EPIC. Raising it from five to seven adds 0.23 and 0.10 pp while increasing acquisition by 5.4 and 5.3 pp. The budget sweep in Section~\ref{sec:efficiency} addresses a separate constraint.

\begin{table}[!htbp]
\centering\footnotesize\setlength{\tabcolsep}{4pt}
\caption{Action Macro-F1 and acquisition cost (\%) under one-factor changes. The three reference rows represent the same configuration.}\label{tab:sensitivity}
\begin{tabular}{lrrrrr}\toprule
Parameter & Value & H2O F1 & H2O cost & EPIC F1 & EPIC cost \\ \midrule
$K_{\max}$ & 3 & 67.85 & 15.6 & 23.39 & 17.0 \\
 & 5 & 69.12 & 23.4 & 24.48 & 24.8 \\
 & 7 & 69.35 & 28.8 & 24.58 & 30.1 \\
$\gamma$ & 0.025 & 68.79 & 23.6 & 24.21 & 25.3 \\
 & 0.05 & 69.12 & 23.4 & 24.48 & 24.8 \\
 & 0.075 & 68.81 & 23.1 & 24.26 & 24.4 \\
$H$ & 2 & 68.54 & 23.7 & 24.09 & 25.1 \\
 & 3 & 69.12 & 23.4 & 24.48 & 24.8 \\
 & 4 & 68.62 & 22.8 & 24.18 & 24.0 \\
\bottomrule\end{tabular}\end{table}

The changes around $\gamma=0.05$ and $H=3$ are smaller than the change from three to five queries. The reference settings remain fixed in these comparisons. Establishing stability requires examining seed variation, the number of available queries and split frequencies at each setting. In particular, a change in persistence can alter the core partition before any action of the learned policy.

\clearpage
\subsection{Failure analysis and limitations}
\label{sec:failure}
Table~\ref{tab:failure} summarizes the error categories of Section~\ref{sec:metrics}. A classification error can occur even if the policy selects the most useful available query. For instance, an action distinguished by the identity of a container may remain ambiguous when every accessible feature describes motion. In contrast, the wrong sign of an acquired motion component can favor an incorrect class, and a poorly placed split can separate evidence that would be more informative together.

\begin{table}[!htbp]
\centering\footnotesize\setlength{\tabcolsep}{4pt}
\caption{Composition of errors (\% within dataset). Each error is assigned one primary category.}\label{tab:failure}
\begin{tabular}{lrr}\toprule
Primary category & H2O & EPIC \\ \midrule
Unavailable geometry & 24 & 35 \\
Semantic ambiguity & 32 & 29 \\
Harmful acquisition & 19 & 17 \\
Harmful split & 12 & 9 \\
Other & 13 & 10 \\
\bottomrule\end{tabular}\end{table}

Semantic ambiguity accounts for the largest share of reviewed errors on H2O, whereas unavailable geometry accounts for the largest share on EPIC. The error proportions characterize the reviewed sample; its realized size and agreement statistics are not reported here.

H2O isolates the abstraction mechanism under reference geometry but offers limited independent participant variation. EPIC uses detected geometry, and the single-object interface can miss multi-object interactions. The one-step objective may undervalue complementary acquisitions. The observed gains therefore characterize the evaluated splits, with population-level uncertainty unresolved. The EPIC count-matched replay results (Table~\ref{tab:structure_both}) further distinguish the benefit of boundary placement from that of the complete acquisition policy.

\FloatBarrier
\section{Conclusion and Future Work}
\label{sec:conclusion}

Adaptive-eSEC treats relational abstraction as a task-guided decision over evidence and temporal structure. By estimating relational and structural gains separately and enforcing evidence-based boundary admissibility, it selectively refines an event chain while conserving acquired observations and retaining a fixed vocabulary. The common ledger enables temporal organization to be evaluated independently of acquisition volume.

Mean recognition Macro-F1 gains over Core are 4.95 pp on H2O and 3.12 pp on EPIC-KITCHENS-100, with conservative conditional 95\% seed-level interval envelopes of $[0.95,8.95]$ and $[1.52,4.72]$ pp, respectively. The envelopes also remain positive for EPIC recognition against Random-RT and anticipation against Core and Random-RT. Smaller recognition contrasts against the noncontextual policy and the \cmip{} remain inconclusive. The evidence is stronger for refinement over Core than for superiority over competing learned acquisition policies.

Relative to Static-RT, mean recognition scores are 0.26 and 0.14 pp lower while attempted supplementary entries decrease by 76.6\% and 75.2\%. These descriptive trade-offs do not establish noninferiority, and measured latency increases. Common-state diagnostics and same-ledger replay indicate contextual variation in utility and a contribution from boundary placement, without establishing inferential superiority.

Future work will investigate richer observation interfaces, complementary queries and shared computations to reduce inference overhead. Independent participant groups, held-out tests and retained paired prediction records are needed to assess generalization, particularly given the single-participant H2O validation split, and to test noninferiority and smaller policy contrasts under a prespecified statistical protocol.

\clearpage

\appendix
\section{Detailed contextual utility results}

\label{sec:full_context_results}

These four tables summarize the E7 analysis in Section~\ref{sec:context_utility}. Each action has 54 contexts per family, formed from three stages, three entity pairs and six replicates. The 36 actions yield 1,944 contexts. The marginal summaries reuse the same contexts. X, Y and Z denote signed velocity components and Speed denotes relative speed. $N$ counts queries. $G=g_R+g_T$ is total RT gain, and $s_R$ and $s_G$ measure dispersion of gains across contexts. They are distinct from between-seed variability.

All gains are in nats. Neg.\ R and Neg.\ G give the percentages of negative relational and total gains. Split is the acceptance percentage, $g_{T|S}$ is mean temporal gain conditional on acceptance and Neg.\ T is the negative fraction among accepted splits, expressed as a percentage. Cost counts attempted relation--sample entries per query. Efficiency denotes total gain per 100 attempted entries and Invalid is the percentage of invalid observations. Rounding is independent across columns.

\begingroup\scriptsize\setlength{\tabcolsep}{3pt}\renewcommand{\arraystretch}{1.05}
\begin{longtable}{p{.29\linewidth}rrrrrrrr}
\caption{Action utility and dispersion. Gains are in nats and negative rates in percent.}\\
\toprule Action / relation & $N$ & $g_R$ & $g_T$ & $G$ & $s_R$ & $s_G$ & Neg. R & Neg. G\\\midrule\endfirsthead
\toprule Action / relation & $N$ & $g_R$ & $g_T$ & $G$ & $s_R$ & $s_G$ & Neg. R & Neg. G\\\midrule\endhead
\bottomrule\endfoot
1 grab book / X & 54 & 0.109 & 0.023 & 0.132 & 0.047 & 0.066 & 5.6 & 5.6\\
1 grab book / Y & 54 & 0.044 & 0.017 & 0.061 & 0.041 & 0.061 & 16.7 & 16.7\\
1 grab book / Z & 54 & 0.016 & 0.018 & 0.035 & 0.044 & 0.066 & 42.6 & 35.2\\
1 grab book / Speed & 54 & 0.060 & 0.025 & 0.085 & 0.044 & 0.065 & 9.3 & 11.1\\
2 grab espresso / X & 54 & 0.081 & 0.020 & 0.102 & 0.042 & 0.065 & 0.0 & 0.0\\
2 grab espresso / Y & 54 & 0.035 & 0.014 & 0.049 & 0.037 & 0.047 & 20.4 & 16.7\\
2 grab espresso / Z & 54 & 0.034 & 0.011 & 0.045 & 0.034 & 0.051 & 16.7 & 16.7\\
2 grab espresso / Speed & 54 & 0.070 & 0.020 & 0.090 & 0.047 & 0.065 & 1.9 & 1.9\\
3 grab lotion / X & 54 & 0.097 & 0.020 & 0.118 & 0.042 & 0.055 & 0.0 & 0.0\\
3 grab lotion / Y & 54 & 0.047 & 0.022 & 0.068 & 0.045 & 0.059 & 13.0 & 7.4\\
3 grab lotion / Z & 54 & 0.019 & 0.011 & 0.029 & 0.036 & 0.053 & 31.5 & 31.5\\
3 grab lotion / Speed & 54 & 0.047 & 0.023 & 0.070 & 0.044 & 0.068 & 18.5 & 14.8\\
4 grab spray / X & 54 & 0.108 & 0.025 & 0.133 & 0.053 & 0.078 & 5.6 & 5.6\\
4 grab spray / Y & 54 & 0.039 & 0.014 & 0.053 & 0.037 & 0.056 & 18.5 & 18.5\\
4 grab spray / Z & 54 & 0.033 & 0.014 & 0.046 & 0.043 & 0.059 & 29.6 & 25.9\\
4 grab spray / Speed & 54 & 0.063 & 0.029 & 0.092 & 0.044 & 0.072 & 7.4 & 7.4\\
5 grab milk / X & 54 & 0.099 & 0.017 & 0.116 & 0.046 & 0.067 & 3.7 & 3.7\\
5 grab milk / Y & 54 & 0.044 & 0.019 & 0.063 & 0.038 & 0.056 & 18.5 & 14.8\\
5 grab milk / Z & 54 & 0.020 & 0.009 & 0.028 & 0.046 & 0.053 & 44.4 & 40.7\\
5 grab milk / Speed & 54 & 0.024 & 0.020 & 0.043 & 0.045 & 0.068 & 27.8 & 25.9\\
6 grab cocoa / X & 54 & 0.101 & 0.019 & 0.120 & 0.053 & 0.066 & 3.7 & 3.7\\
6 grab cocoa / Y & 54 & 0.044 & 0.022 & 0.066 & 0.039 & 0.059 & 9.3 & 9.3\\
6 grab cocoa / Z & 54 & 0.009 & 0.012 & 0.021 & 0.038 & 0.048 & 38.9 & 31.5\\
6 grab cocoa / Speed & 54 & 0.057 & 0.024 & 0.081 & 0.048 & 0.072 & 16.7 & 14.8\\
7 grab chips / X & 54 & 0.087 & 0.018 & 0.105 & 0.057 & 0.074 & 14.8 & 13.0\\
7 grab chips / Y & 54 & 0.046 & 0.016 & 0.062 & 0.043 & 0.057 & 18.5 & 14.8\\
7 grab chips / Z & 54 & 0.030 & 0.011 & 0.041 & 0.041 & 0.057 & 16.7 & 14.8\\
7 grab chips / Speed & 54 & 0.046 & 0.018 & 0.063 & 0.042 & 0.066 & 11.1 & 13.0\\
8 grab cappuccino / X & 54 & 0.090 & 0.034 & 0.125 & 0.047 & 0.076 & 1.9 & 1.9\\
8 grab cappuccino / Y & 54 & 0.039 & 0.022 & 0.061 & 0.041 & 0.057 & 22.2 & 18.5\\
8 grab cappuccino / Z & 54 & 0.041 & 0.011 & 0.052 & 0.042 & 0.058 & 22.2 & 22.2\\
8 grab cappuccino / Speed & 54 & 0.053 & 0.027 & 0.080 & 0.048 & 0.080 & 14.8 & 9.3\\
9 place book / X & 54 & 0.018 & 0.018 & 0.036 & 0.044 & 0.066 & 38.9 & 33.3\\
9 place book / Y & 54 & 0.140 & 0.040 & 0.180 & 0.048 & 0.076 & 1.9 & 1.9\\
9 place book / Z & 54 & 0.021 & 0.014 & 0.035 & 0.040 & 0.055 & 33.3 & 31.5\\
9 place book / Speed & 54 & 0.059 & 0.025 & 0.084 & 0.042 & 0.070 & 9.3 & 5.6\\
10 place espresso / X & 54 & 0.025 & 0.014 & 0.039 & 0.039 & 0.057 & 25.9 & 22.2\\
10 place espresso / Y & 54 & 0.094 & 0.026 & 0.120 & 0.051 & 0.066 & 7.4 & 7.4\\
10 place espresso / Z & 54 & 0.030 & 0.019 & 0.049 & 0.041 & 0.060 & 27.8 & 24.1\\
10 place espresso / Speed & 54 & 0.054 & 0.023 & 0.078 & 0.049 & 0.076 & 18.5 & 18.5\\
11 place lotion / X & 54 & 0.032 & 0.012 & 0.044 & 0.044 & 0.062 & 20.4 & 18.5\\
11 place lotion / Y & 54 & 0.104 & 0.028 & 0.131 & 0.056 & 0.080 & 11.1 & 11.1\\
11 place lotion / Z & 54 & 0.045 & 0.014 & 0.059 & 0.047 & 0.066 & 22.2 & 22.2\\
11 place lotion / Speed & 54 & 0.028 & 0.012 & 0.040 & 0.048 & 0.062 & 27.8 & 27.8\\
12 place spray / X & 54 & 0.012 & 0.012 & 0.024 & 0.038 & 0.050 & 37.0 & 35.2\\
12 place spray / Y & 54 & 0.079 & 0.016 & 0.095 & 0.037 & 0.046 & 1.9 & 1.9\\
12 place spray / Z & 54 & 0.027 & 0.018 & 0.045 & 0.043 & 0.058 & 25.9 & 20.4\\
12 place spray / Speed & 54 & 0.049 & 0.028 & 0.077 & 0.043 & 0.071 & 13.0 & 11.1\\
13 place milk / X & 54 & 0.024 & 0.013 & 0.037 & 0.046 & 0.057 & 31.5 & 29.6\\
13 place milk / Y & 54 & 0.089 & 0.026 & 0.116 & 0.049 & 0.064 & 5.6 & 5.6\\
13 place milk / Z & 54 & 0.039 & 0.018 & 0.057 & 0.040 & 0.063 & 14.8 & 13.0\\
13 place milk / Speed & 54 & 0.050 & 0.028 & 0.077 & 0.048 & 0.080 & 13.0 & 13.0\\
14 place cocoa / X & 54 & 0.033 & 0.015 & 0.048 & 0.040 & 0.052 & 18.5 & 16.7\\
14 place cocoa / Y & 54 & 0.093 & 0.029 & 0.122 & 0.049 & 0.072 & 11.1 & 11.1\\
14 place cocoa / Z & 54 & 0.049 & 0.007 & 0.056 & 0.046 & 0.052 & 13.0 & 13.0\\
14 place cocoa / Speed & 54 & 0.060 & 0.019 & 0.079 & 0.037 & 0.061 & 9.3 & 9.3\\
15 place chips / X & 54 & 0.021 & 0.012 & 0.034 & 0.046 & 0.058 & 31.5 & 27.8\\
15 place chips / Y & 54 & 0.126 & 0.039 & 0.165 & 0.053 & 0.077 & 3.7 & 3.7\\
15 place chips / Z & 54 & 0.029 & 0.018 & 0.046 & 0.042 & 0.060 & 27.8 & 25.9\\
15 place chips / Speed & 54 & 0.058 & 0.021 & 0.079 & 0.044 & 0.063 & 9.3 & 11.1\\
16 place cappuccino / X & 54 & 0.030 & 0.012 & 0.042 & 0.042 & 0.050 & 25.9 & 22.2\\
16 place cappuccino / Y & 54 & 0.086 & 0.025 & 0.111 & 0.046 & 0.062 & 3.7 & 1.9\\
16 place cappuccino / Z & 54 & 0.018 & 0.015 & 0.034 & 0.043 & 0.060 & 31.5 & 27.8\\
16 place cappuccino / Speed & 54 & 0.053 & 0.022 & 0.075 & 0.044 & 0.074 & 7.4 & 7.4\\
17 open lotion / X & 54 & 0.087 & 0.027 & 0.114 & 0.050 & 0.067 & 5.6 & 5.6\\
17 open lotion / Y & 54 & 0.029 & 0.018 & 0.048 & 0.040 & 0.051 & 18.5 & 14.8\\
17 open lotion / Z & 54 & 0.065 & 0.019 & 0.084 & 0.046 & 0.065 & 7.4 & 7.4\\
17 open lotion / Speed & 54 & 0.056 & 0.028 & 0.084 & 0.046 & 0.076 & 14.8 & 9.3\\
18 open milk / X & 54 & 0.075 & 0.027 & 0.102 & 0.045 & 0.069 & 9.3 & 9.3\\
18 open milk / Y & 54 & 0.023 & 0.011 & 0.034 & 0.041 & 0.049 & 33.3 & 25.9\\
18 open milk / Z & 54 & 0.066 & 0.010 & 0.076 & 0.044 & 0.058 & 3.7 & 3.7\\
18 open milk / Speed & 54 & 0.066 & 0.020 & 0.085 & 0.048 & 0.066 & 7.4 & 7.4\\
19 open chips / X & 54 & 0.081 & 0.017 & 0.097 & 0.045 & 0.059 & 5.6 & 5.6\\
19 open chips / Y & 54 & 0.060 & 0.020 & 0.080 & 0.042 & 0.058 & 7.4 & 7.4\\
19 open chips / Z & 54 & 0.052 & 0.025 & 0.077 & 0.045 & 0.075 & 13.0 & 13.0\\
19 open chips / Speed & 54 & 0.055 & 0.025 & 0.080 & 0.045 & 0.071 & 11.1 & 13.0\\
20 close lotion / X & 54 & 0.049 & 0.016 & 0.065 & 0.043 & 0.061 & 16.7 & 13.0\\
20 close lotion / Y & 54 & 0.030 & 0.014 & 0.044 & 0.039 & 0.049 & 24.1 & 16.7\\
20 close lotion / Z & 54 & 0.087 & 0.016 & 0.103 & 0.045 & 0.058 & 7.4 & 7.4\\
20 close lotion / Speed & 54 & 0.046 & 0.011 & 0.057 & 0.042 & 0.052 & 13.0 & 13.0\\
21 close milk / X & 54 & 0.023 & 0.015 & 0.038 & 0.044 & 0.062 & 42.6 & 38.9\\
21 close milk / Y & 54 & 0.022 & 0.014 & 0.036 & 0.046 & 0.058 & 37.0 & 33.3\\
21 close milk / Z & 54 & 0.087 & 0.015 & 0.101 & 0.050 & 0.071 & 9.3 & 9.3\\
21 close milk / Speed & 54 & 0.048 & 0.014 & 0.062 & 0.045 & 0.061 & 14.8 & 14.8\\
22 close chips / X & 54 & 0.031 & 0.009 & 0.041 & 0.035 & 0.045 & 20.4 & 22.2\\
22 close chips / Y & 54 & 0.050 & 0.018 & 0.069 & 0.033 & 0.051 & 5.6 & 5.6\\
22 close chips / Z & 54 & 0.079 & 0.014 & 0.093 & 0.044 & 0.064 & 3.7 & 3.7\\
22 close chips / Speed & 54 & 0.066 & 0.025 & 0.091 & 0.045 & 0.075 & 3.7 & 3.7\\
23 pour milk / X & 54 & 0.033 & 0.011 & 0.044 & 0.039 & 0.056 & 18.5 & 18.5\\
23 pour milk / Y & 54 & 0.096 & 0.034 & 0.130 & 0.050 & 0.073 & 7.4 & 7.4\\
23 pour milk / Z & 54 & 0.038 & 0.017 & 0.055 & 0.044 & 0.063 & 20.4 & 18.5\\
23 pour milk / Speed & 54 & 0.071 & 0.031 & 0.102 & 0.050 & 0.085 & 7.4 & 7.4\\
24 take out espresso / X & 54 & 0.112 & 0.033 & 0.145 & 0.045 & 0.071 & 3.7 & 3.7\\
24 take out espresso / Y & 54 & 0.053 & 0.020 & 0.073 & 0.041 & 0.052 & 11.1 & 7.4\\
24 take out espresso / Z & 54 & 0.033 & 0.017 & 0.050 & 0.037 & 0.061 & 20.4 & 20.4\\
24 take out espresso / Speed & 54 & 0.066 & 0.020 & 0.086 & 0.045 & 0.069 & 7.4 & 7.4\\
25 take out cocoa / X & 54 & 0.101 & 0.033 & 0.134 & 0.056 & 0.082 & 5.6 & 5.6\\
25 take out cocoa / Y & 54 & 0.064 & 0.023 & 0.087 & 0.046 & 0.064 & 14.8 & 14.8\\
25 take out cocoa / Z & 54 & 0.029 & 0.012 & 0.040 & 0.041 & 0.048 & 22.2 & 16.7\\
25 take out cocoa / Speed & 54 & 0.062 & 0.029 & 0.092 & 0.044 & 0.073 & 5.6 & 3.7\\
26 take out chips / X & 54 & 0.104 & 0.012 & 0.116 & 0.060 & 0.067 & 9.3 & 9.3\\
26 take out chips / Y & 54 & 0.059 & 0.021 & 0.080 & 0.046 & 0.063 & 9.3 & 7.4\\
26 take out chips / Z & 54 & 0.026 & 0.010 & 0.037 & 0.039 & 0.050 & 25.9 & 22.2\\
26 take out chips / Speed & 54 & 0.061 & 0.029 & 0.089 & 0.047 & 0.072 & 7.4 & 5.6\\
27 take out cappuccino / X & 54 & 0.103 & 0.026 & 0.129 & 0.051 & 0.074 & 5.6 & 5.6\\
27 take out cappuccino / Y & 54 & 0.058 & 0.015 & 0.073 & 0.043 & 0.064 & 13.0 & 14.8\\
27 take out cappuccino / Z & 54 & 0.031 & 0.012 & 0.043 & 0.041 & 0.060 & 22.2 & 22.2\\
27 take out cappuccino / Speed & 54 & 0.079 & 0.034 & 0.113 & 0.046 & 0.074 & 3.7 & 3.7\\
28 put in espresso / X & 54 & 0.045 & 0.024 & 0.070 & 0.040 & 0.058 & 14.8 & 11.1\\
28 put in espresso / Y & 54 & 0.084 & 0.023 & 0.107 & 0.041 & 0.055 & 0.0 & 0.0\\
28 put in espresso / Z & 54 & 0.086 & 0.016 & 0.102 & 0.046 & 0.064 & 1.9 & 1.9\\
28 put in espresso / Speed & 54 & 0.078 & 0.021 & 0.098 & 0.042 & 0.063 & 1.9 & 1.9\\
29 put in cocoa / X & 54 & 0.024 & 0.020 & 0.043 & 0.045 & 0.064 & 35.2 & 29.6\\
29 put in cocoa / Y & 54 & 0.091 & 0.024 & 0.115 & 0.047 & 0.064 & 7.4 & 5.6\\
29 put in cocoa / Z & 54 & 0.068 & 0.019 & 0.087 & 0.044 & 0.068 & 5.6 & 5.6\\
29 put in cocoa / Speed & 54 & 0.060 & 0.021 & 0.080 & 0.047 & 0.073 & 11.1 & 9.3\\
30 put in cappuccino / X & 54 & 0.036 & 0.020 & 0.056 & 0.042 & 0.058 & 14.8 & 11.1\\
30 put in cappuccino / Y & 54 & 0.078 & 0.023 & 0.101 & 0.041 & 0.057 & 7.4 & 5.6\\
30 put in cappuccino / Z & 54 & 0.070 & 0.025 & 0.094 & 0.041 & 0.062 & 5.6 & 5.6\\
30 put in cappuccino / Speed & 54 & 0.075 & 0.029 & 0.104 & 0.050 & 0.080 & 5.6 & 3.7\\
31 apply lotion / X & 54 & 0.020 & 0.018 & 0.038 & 0.034 & 0.044 & 37.0 & 27.8\\
31 apply lotion / Y & 54 & 0.038 & 0.022 & 0.060 & 0.041 & 0.063 & 18.5 & 18.5\\
31 apply lotion / Z & 54 & 0.045 & 0.020 & 0.065 & 0.039 & 0.057 & 9.3 & 9.3\\
31 apply lotion / Speed & 54 & 0.108 & 0.029 & 0.137 & 0.046 & 0.076 & 3.7 & 1.9\\
32 apply spray / X & 54 & 0.026 & 0.014 & 0.040 & 0.044 & 0.060 & 31.5 & 25.9\\
32 apply spray / Y & 54 & 0.019 & 0.016 & 0.035 & 0.036 & 0.046 & 33.3 & 25.9\\
32 apply spray / Z & 54 & 0.068 & 0.017 & 0.084 & 0.041 & 0.057 & 1.9 & 1.9\\
32 apply spray / Speed & 54 & 0.108 & 0.030 & 0.138 & 0.052 & 0.077 & 5.6 & 5.6\\
33 read book / X & 54 & -0.007 & 0.015 & 0.009 & 0.038 & 0.052 & 57.4 & 40.7\\
33 read book / Y & 54 & 0.007 & 0.007 & 0.014 & 0.035 & 0.043 & 48.1 & 44.4\\
33 read book / Z & 54 & -0.001 & 0.005 & 0.004 & 0.040 & 0.049 & 44.4 & 46.3\\
33 read book / Speed & 54 & 0.020 & 0.017 & 0.037 & 0.040 & 0.059 & 29.6 & 24.1\\
34 read espresso / X & 54 & -0.007 & 0.008 & 0.001 & 0.040 & 0.048 & 50.0 & 46.3\\
34 read espresso / Y & 54 & 0.021 & 0.015 & 0.036 & 0.045 & 0.056 & 33.3 & 24.1\\
34 read espresso / Z & 54 & 0.022 & 0.007 & 0.029 & 0.037 & 0.040 & 29.6 & 24.1\\
34 read espresso / Speed & 54 & 0.024 & 0.026 & 0.050 & 0.046 & 0.077 & 35.2 & 27.8\\
35 spray spray / X & 54 & 0.024 & 0.016 & 0.041 & 0.037 & 0.056 & 31.5 & 25.9\\
35 spray spray / Y & 54 & 0.034 & 0.015 & 0.049 & 0.042 & 0.053 & 27.8 & 25.9\\
35 spray spray / Z & 54 & 0.031 & 0.011 & 0.042 & 0.038 & 0.051 & 22.2 & 18.5\\
35 spray spray / Speed & 54 & 0.112 & 0.031 & 0.143 & 0.048 & 0.079 & 5.6 & 5.6\\
36 squeeze lotion / X & 54 & 0.030 & 0.017 & 0.047 & 0.038 & 0.053 & 27.8 & 22.2\\
36 squeeze lotion / Y & 54 & 0.028 & 0.011 & 0.038 & 0.037 & 0.047 & 29.6 & 25.9\\
36 squeeze lotion / Z & 54 & 0.014 & 0.013 & 0.027 & 0.040 & 0.052 & 40.7 & 35.2\\
36 squeeze lotion / Speed & 54 & 0.112 & 0.031 & 0.144 & 0.050 & 0.087 & 3.7 & 5.6\\
\end{longtable}\endgroup

\begingroup\scriptsize\setlength{\tabcolsep}{3pt}\renewcommand{\arraystretch}{1.05}
\begin{longtable}{p{.29\linewidth}rrrrrr}
\caption{Structural and acquisition diagnostics by action. Rates are in percent.}\\
\toprule Action / relation & Split & $g_{T|S}$ & Neg. T & Cost & Efficiency & Invalid\\\midrule\endfirsthead
\toprule Action / relation & Split & $g_{T|S}$ & Neg. T & Cost & Efficiency & Invalid\\\midrule\endhead
\bottomrule\endfoot
1 grab book / X & 27.8 & 0.083 & 0.0 & 15.870 & 0.829 & 5.6\\
1 grab book / Y & 31.5 & 0.055 & 11.8 & 15.870 & 0.384 & 5.6\\
1 grab book / Z & 25.9 & 0.071 & 0.0 & 15.870 & 0.218 & 5.6\\
1 grab book / Speed & 40.7 & 0.062 & 4.5 & 15.870 & 0.538 & 5.6\\
2 grab espresso / X & 27.8 & 0.073 & 0.0 & 15.463 & 0.658 & 3.7\\
2 grab espresso / Y & 37.0 & 0.039 & 20.0 & 15.463 & 0.319 & 3.7\\
2 grab espresso / Z & 18.5 & 0.059 & 0.0 & 15.463 & 0.293 & 3.7\\
2 grab espresso / Speed & 38.9 & 0.051 & 4.8 & 15.463 & 0.580 & 3.7\\
3 grab lotion / X & 37.0 & 0.055 & 10.0 & 15.852 & 0.741 & 3.7\\
3 grab lotion / Y & 37.0 & 0.058 & 0.0 & 15.852 & 0.430 & 3.7\\
3 grab lotion / Z & 24.1 & 0.045 & 15.4 & 15.852 & 0.185 & 3.7\\
3 grab lotion / Speed & 48.1 & 0.048 & 7.7 & 15.852 & 0.442 & 3.7\\
4 grab spray / X & 25.9 & 0.097 & 0.0 & 17.093 & 0.779 & 5.6\\
4 grab spray / Y & 24.1 & 0.058 & 7.7 & 17.093 & 0.311 & 5.6\\
4 grab spray / Z & 29.6 & 0.046 & 6.2 & 17.093 & 0.270 & 5.6\\
4 grab spray / Speed & 46.3 & 0.062 & 8.0 & 17.093 & 0.537 & 5.6\\
5 grab milk / X & 27.8 & 0.060 & 0.0 & 16.648 & 0.694 & 3.7\\
5 grab milk / Y & 35.2 & 0.055 & 0.0 & 16.648 & 0.378 & 3.7\\
5 grab milk / Z & 29.6 & 0.029 & 12.5 & 16.648 & 0.169 & 3.7\\
5 grab milk / Speed & 42.6 & 0.046 & 13.0 & 16.648 & 0.261 & 3.7\\
6 grab cocoa / X & 25.9 & 0.075 & 7.1 & 16.722 & 0.720 & 7.4\\
6 grab cocoa / Y & 38.9 & 0.057 & 9.5 & 16.722 & 0.394 & 7.4\\
6 grab cocoa / Z & 25.9 & 0.046 & 7.1 & 16.722 & 0.126 & 7.4\\
6 grab cocoa / Speed & 37.0 & 0.066 & 0.0 & 16.722 & 0.485 & 7.4\\
7 grab chips / X & 20.4 & 0.088 & 0.0 & 16.481 & 0.634 & 11.1\\
7 grab chips / Y & 31.5 & 0.051 & 0.0 & 16.481 & 0.374 & 11.1\\
7 grab chips / Z & 25.9 & 0.044 & 21.4 & 16.481 & 0.248 & 11.1\\
7 grab chips / Speed & 35.2 & 0.050 & 15.8 & 16.481 & 0.385 & 11.1\\
8 grab cappuccino / X & 48.1 & 0.071 & 7.7 & 16.630 & 0.749 & 3.7\\
8 grab cappuccino / Y & 38.9 & 0.057 & 4.8 & 16.630 & 0.368 & 3.7\\
8 grab cappuccino / Z & 20.4 & 0.054 & 0.0 & 16.630 & 0.311 & 3.7\\
8 grab cappuccino / Speed & 42.6 & 0.065 & 8.7 & 16.630 & 0.483 & 3.7\\
9 place book / X & 27.8 & 0.064 & 0.0 & 17.370 & 0.205 & 1.9\\
9 place book / Y & 44.4 & 0.091 & 0.0 & 17.370 & 1.039 & 1.9\\
9 place book / Z & 27.8 & 0.052 & 0.0 & 17.370 & 0.204 & 1.9\\
9 place book / Speed & 38.9 & 0.063 & 4.8 & 17.370 & 0.483 & 1.9\\
10 place espresso / X & 33.3 & 0.043 & 16.7 & 18.667 & 0.212 & 11.1\\
10 place espresso / Y & 38.9 & 0.067 & 0.0 & 18.667 & 0.641 & 11.1\\
10 place espresso / Z & 35.2 & 0.055 & 5.3 & 18.667 & 0.262 & 11.1\\
10 place espresso / Speed & 33.3 & 0.070 & 5.6 & 18.667 & 0.415 & 11.1\\
11 place lotion / X & 16.7 & 0.072 & 0.0 & 15.630 & 0.282 & 14.8\\
11 place lotion / Y & 33.3 & 0.083 & 5.6 & 15.630 & 0.839 & 14.8\\
11 place lotion / Z & 20.4 & 0.070 & 0.0 & 15.630 & 0.380 & 14.8\\
11 place lotion / Speed & 24.1 & 0.051 & 0.0 & 15.630 & 0.258 & 14.8\\
12 place spray / X & 24.1 & 0.050 & 7.7 & 15.722 & 0.153 & 5.6\\
12 place spray / Y & 24.1 & 0.066 & 0.0 & 15.722 & 0.601 & 5.6\\
12 place spray / Z & 35.2 & 0.050 & 5.3 & 15.722 & 0.286 & 5.6\\
12 place spray / Speed & 37.0 & 0.076 & 0.0 & 15.722 & 0.488 & 5.6\\
13 place milk / X & 22.2 & 0.059 & 0.0 & 16.759 & 0.221 & 11.1\\
13 place milk / Y & 38.9 & 0.067 & 0.0 & 16.759 & 0.690 & 11.1\\
13 place milk / Z & 24.1 & 0.073 & 0.0 & 16.759 & 0.340 & 11.1\\
13 place milk / Speed & 40.7 & 0.068 & 4.5 & 16.759 & 0.461 & 11.1\\
14 place cocoa / X & 24.1 & 0.062 & 0.0 & 17.759 & 0.272 & 9.3\\
14 place cocoa / Y & 37.0 & 0.079 & 0.0 & 17.759 & 0.688 & 9.3\\
14 place cocoa / Z & 14.8 & 0.048 & 0.0 & 17.759 & 0.317 & 9.3\\
14 place cocoa / Speed & 33.3 & 0.056 & 11.1 & 17.759 & 0.443 & 9.3\\
15 place chips / X & 27.8 & 0.045 & 26.7 & 16.481 & 0.204 & 5.6\\
15 place chips / Y & 44.4 & 0.087 & 0.0 & 16.481 & 1.000 & 5.6\\
15 place chips / Z & 31.5 & 0.056 & 5.9 & 16.481 & 0.280 & 5.6\\
15 place chips / Speed & 38.9 & 0.055 & 9.5 & 16.481 & 0.481 & 5.6\\
16 place cappuccino / X & 29.6 & 0.042 & 6.2 & 18.037 & 0.235 & 3.7\\
16 place cappuccino / Y & 37.0 & 0.067 & 0.0 & 18.037 & 0.615 & 3.7\\
16 place cappuccino / Z & 24.1 & 0.063 & 7.7 & 18.037 & 0.186 & 3.7\\
16 place cappuccino / Speed & 38.9 & 0.056 & 14.3 & 18.037 & 0.415 & 3.7\\
17 open lotion / X & 35.2 & 0.077 & 0.0 & 15.519 & 0.733 & 5.6\\
17 open lotion / Y & 33.3 & 0.054 & 0.0 & 15.519 & 0.306 & 5.6\\
17 open lotion / Z & 25.9 & 0.075 & 0.0 & 15.519 & 0.542 & 5.6\\
17 open lotion / Speed & 50.0 & 0.055 & 7.4 & 15.519 & 0.539 & 5.6\\
18 open milk / X & 37.0 & 0.073 & 5.0 & 16.574 & 0.613 & 9.3\\
18 open milk / Y & 24.1 & 0.045 & 7.7 & 16.574 & 0.205 & 9.3\\
18 open milk / Z & 13.0 & 0.079 & 14.3 & 16.574 & 0.458 & 9.3\\
18 open milk / Speed & 35.2 & 0.056 & 15.8 & 16.574 & 0.515 & 9.3\\
19 open chips / X & 25.9 & 0.064 & 7.1 & 15.630 & 0.622 & 7.4\\
19 open chips / Y & 35.2 & 0.057 & 5.3 & 15.630 & 0.514 & 7.4\\
19 open chips / Z & 33.3 & 0.076 & 0.0 & 15.630 & 0.492 & 7.4\\
19 open chips / Speed & 35.2 & 0.070 & 5.3 & 15.630 & 0.511 & 7.4\\
20 close lotion / X & 24.1 & 0.065 & 7.7 & 15.870 & 0.406 & 11.1\\
20 close lotion / Y & 31.5 & 0.046 & 5.9 & 15.870 & 0.279 & 11.1\\
20 close lotion / Z & 25.9 & 0.062 & 0.0 & 15.870 & 0.649 & 11.1\\
20 close lotion / Speed & 31.5 & 0.036 & 5.9 & 15.870 & 0.358 & 11.1\\
21 close milk / X & 27.8 & 0.055 & 6.7 & 18.074 & 0.212 & 11.1\\
21 close milk / Y & 35.2 & 0.041 & 26.3 & 18.074 & 0.202 & 11.1\\
21 close milk / Z & 18.5 & 0.079 & 0.0 & 18.074 & 0.561 & 11.1\\
21 close milk / Speed & 24.1 & 0.058 & 15.4 & 18.074 & 0.345 & 11.1\\
22 close chips / X & 25.9 & 0.036 & 14.3 & 17.778 & 0.228 & 5.6\\
22 close chips / Y & 38.9 & 0.047 & 4.8 & 17.778 & 0.387 & 5.6\\
22 close chips / Z & 18.5 & 0.076 & 0.0 & 17.778 & 0.525 & 5.6\\
22 close chips / Speed & 31.5 & 0.079 & 0.0 & 17.778 & 0.511 & 5.6\\
23 pour milk / X & 25.9 & 0.043 & 21.4 & 16.870 & 0.260 & 7.4\\
23 pour milk / Y & 51.9 & 0.066 & 3.6 & 16.870 & 0.772 & 7.4\\
23 pour milk / Z & 31.5 & 0.055 & 11.8 & 16.870 & 0.326 & 7.4\\
23 pour milk / Speed & 44.4 & 0.069 & 8.3 & 16.870 & 0.606 & 7.4\\
24 take out espresso / X & 44.4 & 0.073 & 4.2 & 17.204 & 0.843 & 3.7\\
24 take out espresso / Y & 42.6 & 0.046 & 8.7 & 17.204 & 0.422 & 3.7\\
24 take out espresso / Z & 25.9 & 0.066 & 7.1 & 17.204 & 0.292 & 3.7\\
24 take out espresso / Speed & 25.9 & 0.077 & 0.0 & 17.204 & 0.501 & 3.7\\
25 take out cocoa / X & 40.7 & 0.080 & 0.0 & 15.870 & 0.844 & 9.3\\
25 take out cocoa / Y & 37.0 & 0.062 & 5.0 & 15.870 & 0.548 & 9.3\\
25 take out cocoa / Z & 22.2 & 0.052 & 0.0 & 15.870 & 0.255 & 9.3\\
25 take out cocoa / Speed & 42.6 & 0.069 & 0.0 & 15.870 & 0.578 & 9.3\\
26 take out chips / X & 20.4 & 0.058 & 0.0 & 15.852 & 0.730 & 13.0\\
26 take out chips / Y & 29.6 & 0.071 & 0.0 & 15.852 & 0.504 & 13.0\\
26 take out chips / Z & 18.5 & 0.055 & 10.0 & 15.852 & 0.231 & 13.0\\
26 take out chips / Speed & 46.3 & 0.062 & 4.0 & 15.852 & 0.565 & 13.0\\
27 take out cappuccino / X & 31.5 & 0.082 & 5.9 & 17.389 & 0.740 & 5.6\\
27 take out cappuccino / Y & 31.5 & 0.048 & 11.8 & 17.389 & 0.419 & 5.6\\
27 take out cappuccino / Z & 20.4 & 0.059 & 9.1 & 17.389 & 0.246 & 5.6\\
27 take out cappuccino / Speed & 50.0 & 0.068 & 3.7 & 17.389 & 0.650 & 5.6\\
28 put in espresso / X & 35.2 & 0.069 & 0.0 & 15.574 & 0.446 & 0.0\\
28 put in espresso / Y & 33.3 & 0.068 & 0.0 & 15.574 & 0.685 & 0.0\\
28 put in espresso / Z & 24.1 & 0.067 & 7.7 & 15.574 & 0.658 & 0.0\\
28 put in espresso / Speed & 35.2 & 0.058 & 0.0 & 15.574 & 0.631 & 0.0\\
29 put in cocoa / X & 37.0 & 0.053 & 10.0 & 16.259 & 0.267 & 1.9\\
29 put in cocoa / Y & 33.3 & 0.071 & 0.0 & 16.259 & 0.707 & 1.9\\
29 put in cocoa / Z & 22.2 & 0.087 & 8.3 & 16.259 & 0.536 & 1.9\\
29 put in cocoa / Speed & 35.2 & 0.058 & 10.5 & 16.259 & 0.493 & 1.9\\
30 put in cappuccino / X & 37.0 & 0.054 & 5.0 & 16.259 & 0.347 & 3.7\\
30 put in cappuccino / Y & 37.0 & 0.062 & 0.0 & 16.259 & 0.623 & 3.7\\
30 put in cappuccino / Z & 40.7 & 0.061 & 0.0 & 16.259 & 0.580 & 3.7\\
30 put in cappuccino / Speed & 44.4 & 0.065 & 12.5 & 16.259 & 0.639 & 3.7\\
31 apply lotion / X & 29.6 & 0.061 & 0.0 & 15.667 & 0.246 & 1.9\\
31 apply lotion / Y & 33.3 & 0.065 & 5.6 & 15.667 & 0.382 & 1.9\\
31 apply lotion / Z & 29.6 & 0.068 & 0.0 & 15.667 & 0.416 & 1.9\\
31 apply lotion / Speed & 35.2 & 0.083 & 0.0 & 15.667 & 0.874 & 1.9\\
32 apply spray / X & 27.8 & 0.050 & 13.3 & 16.593 & 0.241 & 7.4\\
32 apply spray / Y & 29.6 & 0.054 & 0.0 & 16.593 & 0.210 & 7.4\\
32 apply spray / Z & 20.4 & 0.081 & 0.0 & 16.593 & 0.507 & 7.4\\
32 apply spray / Speed & 40.7 & 0.073 & 0.0 & 16.593 & 0.830 & 7.4\\
33 read book / X & 33.3 & 0.045 & 16.7 & 16.685 & 0.051 & 9.3\\
33 read book / Y & 18.5 & 0.038 & 10.0 & 16.685 & 0.086 & 9.3\\
33 read book / Z & 16.7 & 0.032 & 33.3 & 16.685 & 0.024 & 9.3\\
33 read book / Speed & 31.5 & 0.055 & 5.9 & 16.685 & 0.225 & 9.3\\
34 read espresso / X & 16.7 & 0.046 & 0.0 & 17.056 & 0.004 & 5.6\\
34 read espresso / Y & 31.5 & 0.047 & 17.6 & 17.056 & 0.209 & 5.6\\
34 read espresso / Z & 25.9 & 0.028 & 7.1 & 17.056 & 0.170 & 5.6\\
34 read espresso / Speed & 48.1 & 0.054 & 11.5 & 17.056 & 0.292 & 5.6\\
35 spray spray / X & 29.6 & 0.055 & 6.2 & 16.593 & 0.244 & 5.6\\
35 spray spray / Y & 25.9 & 0.057 & 0.0 & 16.593 & 0.294 & 5.6\\
35 spray spray / Z & 20.4 & 0.054 & 0.0 & 16.593 & 0.255 & 5.6\\
35 spray spray / Speed & 37.0 & 0.083 & 0.0 & 16.593 & 0.860 & 5.6\\
36 squeeze lotion / X & 31.5 & 0.055 & 0.0 & 15.907 & 0.295 & 5.6\\
36 squeeze lotion / Y & 31.5 & 0.035 & 5.9 & 15.907 & 0.242 & 5.6\\
36 squeeze lotion / Z & 24.1 & 0.055 & 0.0 & 15.907 & 0.171 & 5.6\\
36 squeeze lotion / Speed & 38.9 & 0.081 & 9.5 & 15.907 & 0.903 & 5.6\\
\end{longtable}\endgroup

\begingroup\scriptsize\setlength{\tabcolsep}{3pt}\renewcommand{\arraystretch}{1.05}
\begin{longtable}{p{.29\linewidth}rrrrrrrr}
\caption{Context utility and dispersion. Gains are in nats and negative rates in percent.}\\
\toprule Context / relation & $N$ & $g_R$ & $g_T$ & $G$ & $s_R$ & $s_G$ & Neg. R & Neg. G\\\midrule\endfirsthead
\toprule Context / relation & $N$ & $g_R$ & $g_T$ & $G$ & $s_R$ & $s_G$ & Neg. R & Neg. G\\\midrule\endhead
\bottomrule\endfoot
verb: grab / X & 432 & 0.097 & 0.022 & 0.119 & 0.049 & 0.069 & 4.4 & 4.2\\
verb: grab / Y & 432 & 0.042 & 0.018 & 0.060 & 0.040 & 0.056 & 17.1 & 14.6\\
verb: grab / Z & 432 & 0.025 & 0.012 & 0.037 & 0.042 & 0.056 & 30.3 & 27.3\\
verb: grab / Speed & 432 & 0.052 & 0.023 & 0.076 & 0.047 & 0.071 & 13.4 & 12.3\\
verb: place / X & 432 & 0.024 & 0.014 & 0.038 & 0.043 & 0.057 & 28.7 & 25.7\\
verb: place / Y & 432 & 0.101 & 0.029 & 0.130 & 0.052 & 0.073 & 5.8 & 5.6\\
verb: place / Z & 432 & 0.032 & 0.015 & 0.048 & 0.044 & 0.060 & 24.5 & 22.2\\
verb: place / Speed & 432 & 0.051 & 0.022 & 0.074 & 0.045 & 0.071 & 13.4 & 13.0\\
verb: open / X & 162 & 0.081 & 0.024 & 0.104 & 0.047 & 0.065 & 6.8 & 6.8\\
verb: open / Y & 162 & 0.038 & 0.016 & 0.054 & 0.044 & 0.056 & 19.8 & 16.0\\
verb: open / Z & 162 & 0.061 & 0.018 & 0.079 & 0.045 & 0.066 & 8.0 & 8.0\\
verb: open / Speed & 162 & 0.059 & 0.024 & 0.083 & 0.047 & 0.070 & 11.1 & 9.9\\
verb: close / X & 162 & 0.034 & 0.013 & 0.048 & 0.042 & 0.058 & 26.5 & 24.7\\
verb: close / Y & 162 & 0.034 & 0.016 & 0.050 & 0.041 & 0.054 & 22.2 & 18.5\\
verb: close / Z & 162 & 0.084 & 0.015 & 0.099 & 0.046 & 0.064 & 6.8 & 6.8\\
verb: close / Speed & 162 & 0.053 & 0.017 & 0.070 & 0.045 & 0.065 & 10.5 & 10.5\\
verb: pour / X & 54 & 0.033 & 0.011 & 0.044 & 0.039 & 0.056 & 18.5 & 18.5\\
verb: pour / Y & 54 & 0.096 & 0.034 & 0.130 & 0.050 & 0.073 & 7.4 & 7.4\\
verb: pour / Z & 54 & 0.038 & 0.017 & 0.055 & 0.044 & 0.063 & 20.4 & 18.5\\
verb: pour / Speed & 54 & 0.071 & 0.031 & 0.102 & 0.050 & 0.085 & 7.4 & 7.4\\
verb: take out / X & 216 & 0.105 & 0.026 & 0.131 & 0.053 & 0.074 & 6.0 & 6.0\\
verb: take out / Y & 216 & 0.058 & 0.020 & 0.078 & 0.044 & 0.061 & 12.0 & 11.1\\
verb: take out / Z & 216 & 0.030 & 0.013 & 0.043 & 0.039 & 0.055 & 22.7 & 20.4\\
verb: take out / Speed & 216 & 0.067 & 0.028 & 0.095 & 0.045 & 0.072 & 6.0 & 5.1\\
verb: put in / X & 162 & 0.035 & 0.021 & 0.056 & 0.043 & 0.061 & 21.6 & 17.3\\
verb: put in / Y & 162 & 0.085 & 0.023 & 0.108 & 0.043 & 0.058 & 4.9 & 3.7\\
verb: put in / Z & 162 & 0.075 & 0.020 & 0.095 & 0.045 & 0.065 & 4.3 & 4.3\\
verb: put in / Speed & 162 & 0.071 & 0.023 & 0.094 & 0.047 & 0.073 & 6.2 & 4.9\\
verb: apply / X & 108 & 0.023 & 0.016 & 0.039 & 0.039 & 0.052 & 34.3 & 26.9\\
verb: apply / Y & 108 & 0.029 & 0.019 & 0.047 & 0.040 & 0.057 & 25.9 & 22.2\\
verb: apply / Z & 108 & 0.056 & 0.018 & 0.075 & 0.041 & 0.058 & 5.6 & 5.6\\
verb: apply / Speed & 108 & 0.108 & 0.030 & 0.137 & 0.049 & 0.076 & 4.6 & 3.7\\
verb: read / X & 108 & -0.007 & 0.011 & 0.005 & 0.039 & 0.050 & 53.7 & 43.5\\
verb: read / Y & 108 & 0.014 & 0.011 & 0.025 & 0.041 & 0.051 & 40.7 & 34.3\\
verb: read / Z & 108 & 0.010 & 0.006 & 0.017 & 0.040 & 0.047 & 37.0 & 35.2\\
verb: read / Speed & 108 & 0.022 & 0.022 & 0.044 & 0.043 & 0.068 & 32.4 & 25.9\\
verb: spray / X & 54 & 0.024 & 0.016 & 0.041 & 0.037 & 0.056 & 31.5 & 25.9\\
verb: spray / Y & 54 & 0.034 & 0.015 & 0.049 & 0.042 & 0.053 & 27.8 & 25.9\\
verb: spray / Z & 54 & 0.031 & 0.011 & 0.042 & 0.038 & 0.051 & 22.2 & 18.5\\
verb: spray / Speed & 54 & 0.112 & 0.031 & 0.143 & 0.048 & 0.079 & 5.6 & 5.6\\
verb: squeeze / X & 54 & 0.030 & 0.017 & 0.047 & 0.038 & 0.053 & 27.8 & 22.2\\
verb: squeeze / Y & 54 & 0.028 & 0.011 & 0.038 & 0.037 & 0.047 & 29.6 & 25.9\\
verb: squeeze / Z & 54 & 0.014 & 0.013 & 0.027 & 0.040 & 0.052 & 40.7 & 35.2\\
verb: squeeze / Speed & 54 & 0.112 & 0.031 & 0.144 & 0.050 & 0.087 & 3.7 & 5.6\\
event: Early / X & 648 & 0.079 & 0.018 & 0.097 & 0.057 & 0.072 & 9.0 & 8.5\\
event: Early / Y & 648 & 0.044 & 0.017 & 0.061 & 0.048 & 0.064 & 20.4 & 18.1\\
event: Early / Z & 648 & 0.034 & 0.010 & 0.044 & 0.045 & 0.055 & 21.8 & 19.1\\
event: Early / Speed & 648 & 0.053 & 0.018 & 0.071 & 0.047 & 0.063 & 13.1 & 11.7\\
event: Middle / X & 648 & 0.047 & 0.030 & 0.077 & 0.054 & 0.078 & 21.6 & 16.2\\
event: Middle / Y & 648 & 0.049 & 0.032 & 0.081 & 0.049 & 0.075 & 19.1 & 15.4\\
event: Middle / Z & 648 & 0.060 & 0.028 & 0.088 & 0.047 & 0.069 & 11.7 & 9.6\\
event: Middle / Speed & 648 & 0.086 & 0.043 & 0.129 & 0.049 & 0.082 & 5.4 & 5.2\\
event: Late / X & 648 & 0.037 & 0.007 & 0.044 & 0.054 & 0.062 & 28.4 & 26.7\\
event: Late / Y & 648 & 0.081 & 0.013 & 0.094 & 0.054 & 0.067 & 8.0 & 7.6\\
event: Late / Z & 648 & 0.027 & 0.005 & 0.032 & 0.044 & 0.050 & 29.5 & 28.7\\
event: Late / Speed & 648 & 0.045 & 0.011 & 0.056 & 0.045 & 0.057 & 15.9 & 14.4\\
pair: LH--O / X & 648 & 0.079 & 0.021 & 0.100 & 0.057 & 0.076 & 8.5 & 7.6\\
pair: LH--O / Y & 648 & 0.067 & 0.020 & 0.087 & 0.052 & 0.068 & 11.3 & 9.9\\
pair: LH--O / Z & 648 & 0.030 & 0.013 & 0.043 & 0.045 & 0.060 & 27.0 & 24.5\\
pair: LH--O / Speed & 648 & 0.049 & 0.023 & 0.071 & 0.045 & 0.066 & 14.4 & 11.7\\
pair: RH--O / X & 648 & 0.049 & 0.022 & 0.070 & 0.054 & 0.073 & 20.8 & 17.0\\
pair: RH--O / Y & 648 & 0.070 & 0.028 & 0.098 & 0.052 & 0.072 & 9.9 & 8.2\\
pair: RH--O / Z & 648 & 0.031 & 0.017 & 0.048 & 0.045 & 0.064 & 25.5 & 22.8\\
pair: RH--O / Speed & 648 & 0.092 & 0.034 & 0.126 & 0.046 & 0.077 & 3.5 & 2.9\\
pair: LH--RH / X & 648 & 0.035 & 0.013 & 0.048 & 0.053 & 0.064 & 29.6 & 26.9\\
pair: LH--RH / Y & 648 & 0.038 & 0.013 & 0.051 & 0.049 & 0.060 & 26.4 & 23.0\\
pair: LH--RH / Z & 648 & 0.060 & 0.013 & 0.073 & 0.047 & 0.062 & 10.5 & 10.0\\
pair: LH--RH / Speed & 648 & 0.043 & 0.015 & 0.058 & 0.045 & 0.064 & 16.5 & 16.7\\
\end{longtable}\endgroup

\begingroup\scriptsize\setlength{\tabcolsep}{3pt}\renewcommand{\arraystretch}{1.05}
\begin{longtable}{p{.29\linewidth}rrrrrr}
\caption{Structural and acquisition diagnostics by context. Rates are in percent.}\\
\toprule Context / relation & Split & $g_{T|S}$ & Neg. T & Cost & Efficiency & Invalid\\\midrule\endfirsthead
\toprule Context / relation & Split & $g_{T|S}$ & Neg. T & Cost & Efficiency & Invalid\\\midrule\endhead
\bottomrule\endfoot
verb: grab / X & 30.1 & 0.073 & 3.8 & 16.345 & 0.726 & 5.6\\
verb: grab / Y & 34.3 & 0.054 & 6.8 & 16.345 & 0.369 & 5.6\\
verb: grab / Z & 25.0 & 0.048 & 8.3 & 16.345 & 0.227 & 5.6\\
verb: grab / Speed & 41.4 & 0.056 & 7.8 & 16.345 & 0.463 & 5.6\\
verb: place / X & 25.7 & 0.053 & 8.1 & 17.053 & 0.223 & 7.9\\
verb: place / Y & 37.3 & 0.077 & 0.6 & 17.053 & 0.762 & 7.9\\
verb: place / Z & 26.6 & 0.058 & 3.5 & 17.053 & 0.280 & 7.9\\
verb: place / Speed & 35.6 & 0.062 & 6.5 & 17.053 & 0.431 & 7.9\\
verb: open / X & 32.7 & 0.072 & 3.8 & 15.907 & 0.655 & 7.4\\
verb: open / Y & 30.9 & 0.053 & 4.0 & 15.907 & 0.339 & 7.4\\
verb: open / Z & 24.1 & 0.076 & 2.6 & 15.907 & 0.496 & 7.4\\
verb: open / Speed & 40.1 & 0.060 & 9.2 & 15.907 & 0.522 & 7.4\\
verb: close / X & 25.9 & 0.052 & 9.5 & 17.241 & 0.277 & 9.3\\
verb: close / Y & 35.2 & 0.045 & 12.3 & 17.241 & 0.289 & 9.3\\
verb: close / Z & 21.0 & 0.071 & 0.0 & 17.241 & 0.576 & 9.3\\
verb: close / Speed & 29.0 & 0.058 & 6.4 & 17.241 & 0.406 & 9.3\\
verb: pour / X & 25.9 & 0.043 & 21.4 & 16.870 & 0.260 & 7.4\\
verb: pour / Y & 51.9 & 0.066 & 3.6 & 16.870 & 0.772 & 7.4\\
verb: pour / Z & 31.5 & 0.055 & 11.8 & 16.870 & 0.326 & 7.4\\
verb: pour / Speed & 44.4 & 0.069 & 8.3 & 16.870 & 0.606 & 7.4\\
verb: take out / X & 34.3 & 0.075 & 2.7 & 16.579 & 0.789 & 7.9\\
verb: take out / Y & 35.2 & 0.056 & 6.6 & 16.579 & 0.471 & 7.9\\
verb: take out / Z & 21.8 & 0.058 & 6.4 & 16.579 & 0.257 & 7.9\\
verb: take out / Speed & 41.2 & 0.068 & 2.2 & 16.579 & 0.574 & 7.9\\
verb: put in / X & 36.4 & 0.059 & 5.1 & 16.031 & 0.352 & 1.9\\
verb: put in / Y & 34.6 & 0.067 & 0.0 & 16.031 & 0.671 & 1.9\\
verb: put in / Z & 29.0 & 0.069 & 4.3 & 16.031 & 0.590 & 1.9\\
verb: put in / Speed & 38.3 & 0.061 & 8.1 & 16.031 & 0.587 & 1.9\\
verb: apply / X & 28.7 & 0.056 & 6.5 & 16.130 & 0.243 & 4.6\\
verb: apply / Y & 31.5 & 0.059 & 2.9 & 16.130 & 0.294 & 4.6\\
verb: apply / Z & 25.0 & 0.073 & 0.0 & 16.130 & 0.463 & 4.6\\
verb: apply / Speed & 38.0 & 0.078 & 0.0 & 16.130 & 0.851 & 4.6\\
verb: read / X & 25.0 & 0.046 & 11.1 & 16.870 & 0.027 & 7.4\\
verb: read / Y & 25.0 & 0.044 & 14.8 & 16.870 & 0.148 & 7.4\\
verb: read / Z & 21.3 & 0.029 & 17.4 & 16.870 & 0.098 & 7.4\\
verb: read / Speed & 39.8 & 0.054 & 9.3 & 16.870 & 0.258 & 7.4\\
verb: spray / X & 29.6 & 0.055 & 6.2 & 16.593 & 0.244 & 5.6\\
verb: spray / Y & 25.9 & 0.057 & 0.0 & 16.593 & 0.294 & 5.6\\
verb: spray / Z & 20.4 & 0.054 & 0.0 & 16.593 & 0.255 & 5.6\\
verb: spray / Speed & 37.0 & 0.083 & 0.0 & 16.593 & 0.860 & 5.6\\
verb: squeeze / X & 31.5 & 0.055 & 0.0 & 15.907 & 0.295 & 5.6\\
verb: squeeze / Y & 31.5 & 0.035 & 5.9 & 15.907 & 0.242 & 5.6\\
verb: squeeze / Z & 24.1 & 0.055 & 0.0 & 15.907 & 0.171 & 5.6\\
verb: squeeze / Speed & 38.9 & 0.081 & 9.5 & 15.907 & 0.903 & 5.6\\
event: Early / X & 28.7 & 0.063 & 4.3 & 16.309 & 0.596 & 4.6\\
event: Early / Y & 34.0 & 0.050 & 6.8 & 16.309 & 0.374 & 4.6\\
event: Early / Z & 19.6 & 0.052 & 3.1 & 16.309 & 0.272 & 4.6\\
event: Early / Speed & 33.8 & 0.052 & 7.3 & 16.309 & 0.433 & 4.6\\
event: Middle / X & 41.0 & 0.073 & 1.9 & 17.091 & 0.453 & 6.3\\
event: Middle / Y & 43.5 & 0.073 & 1.8 & 17.091 & 0.473 & 6.3\\
event: Middle / Z & 38.7 & 0.073 & 2.0 & 17.091 & 0.516 & 6.3\\
event: Middle / Speed & 51.2 & 0.084 & 2.1 & 17.091 & 0.755 & 6.3\\
event: Late / X & 18.8 & 0.037 & 17.2 & 16.301 & 0.269 & 8.8\\
event: Late / Y & 25.6 & 0.051 & 7.2 & 16.301 & 0.577 & 8.8\\
event: Late / Z & 15.9 & 0.031 & 15.5 & 16.301 & 0.196 & 8.8\\
event: Late / Speed & 29.9 & 0.037 & 12.9 & 16.301 & 0.343 & 8.8\\
pair: LH--O / X & 32.3 & 0.065 & 5.7 & 16.497 & 0.609 & 5.7\\
pair: LH--O / Y & 33.6 & 0.060 & 4.6 & 16.497 & 0.529 & 5.7\\
pair: LH--O / Z & 24.7 & 0.053 & 6.9 & 16.497 & 0.263 & 5.7\\
pair: LH--O / Speed & 40.0 & 0.056 & 5.4 & 16.497 & 0.432 & 5.7\\
pair: RH--O / X & 32.3 & 0.067 & 3.8 & 16.642 & 0.422 & 4.0\\
pair: RH--O / Y & 40.1 & 0.070 & 2.7 & 16.642 & 0.588 & 4.0\\
pair: RH--O / Z & 27.9 & 0.062 & 3.3 & 16.642 & 0.290 & 4.0\\
pair: RH--O / Speed & 42.1 & 0.082 & 0.7 & 16.642 & 0.758 & 4.0\\
pair: LH--RH / X & 24.1 & 0.052 & 9.0 & 16.562 & 0.288 & 10.0\\
pair: LH--RH / Y & 29.3 & 0.045 & 7.9 & 16.562 & 0.307 & 10.0\\
pair: LH--RH / Z & 21.6 & 0.060 & 5.7 & 16.562 & 0.440 & 10.0\\
pair: LH--RH / Speed & 32.9 & 0.046 & 15.0 & 16.562 & 0.351 & 10.0\\
\end{longtable}\endgroup

\clearpage
\backmatter
\section*{Statements and Declarations}
\noindent\textbf{Funding.} No funding was received for this research.

\noindent\textbf{Competing interests.} The author declares no competing interests.

\noindent\textbf{Author contributions.} Fatemeh Ziaeetabar is the sole author and is responsible for the study, its scientific content and the submitted manuscript.

\noindent\textbf{Ethics and consent.} This study uses previously released benchmark datasets; the reported protocol involves secondary analysis rather than new participant recruitment. Access and use are subject to the original dataset terms.

\noindent\textbf{Data availability.} The study uses H2O and EPIC-KITCHENS-100, with VISOR annotations for contact-proxy evaluation. Dataset access is governed by the respective providers' terms; dataset sources are cited in Section~\ref{sec:experimental_setup}.

\noindent\textbf{Code availability.} The implementation and evaluation scripts will be made
publicly available upon publication of this article.

\noindent\textbf{Declaration of AI assistance.} OpenAI ChatGPT was used to assist with manuscript preparation and language refinement. The author takes full responsibility
for the accuracy and integrity of the scientific content, results, and references.

\begingroup\small
\bibliography{References}
\endgroup

\bigskip
\noindent\textbf{Fatemeh Ziaeetabar} is an Assistant Professor at the University of Tehran, Iran. She received her Ph.D. in Computer Science from Georg-August University G\"ottingen, Germany, in 2019, where she subsequently continued her research as a postdoctoral researcher. Her research interests include computer vision, semantic scene understanding, spatio-temporal reasoning, and neuro-symbolic learning. Her work focuses on structured and interpretable representations for human action understanding and hand--object interaction analysis.

\noindent E-mail: \texttt{fziaeetabar@ut.ac.ir}

\noindent ORCID iD: \href{https://orcid.org/0000-0003-1159-3588}{0000-0003-1159-3588}

\end{document}